\documentclass[letterpaper,10pt,twocolumn]{article}
\usepackage[letterpaper,margin=0.75in,columnsep=0.33in]{geometry}
\usepackage[T1]{fontenc}
\usepackage{newtxtext}
\usepackage[scaled=0.92]{helvet}
\usepackage{courier}
\usepackage[hyphens]{url}
\usepackage{graphicx}
\usepackage{amsmath} 
\usepackage{amssymb} 
\usepackage{amsthm}  
\usepackage[round,authoryear]{natbib}
\setcitestyle{aysep={}}
\let\cite\citep 
\usepackage{caption}
\usepackage{algorithm}
\usepackage{algorithmic}

\usepackage{todonotes}

\usepackage{booktabs}
\usepackage[table]{xcolor}
\usepackage{adjustbox}

\usepackage{tikz}
\usetikzlibrary{arrows.meta,positioning,fit,backgrounds,calc}
\definecolor{crimson}{RGB}{220,20,60}
\definecolor{cfblue}{RGB}{0,40,255}
\definecolor{fbrick}{RGB}{178,34,34}
\definecolor{aliceblue}{RGB}{225,238,255}
\definecolor{seashell}{RGB}{255,241,232}
\definecolor{steel}{RGB}{70,110,160} 
\definecolor{clay}{RGB}{190,110,70}  

\theoremstyle{definition}
\newtheorem{definition}{Definition}
\newtheorem{example}{Example}
\newtheorem{proposition}{Proposition}

\newcommand{\act}[1]{{\small\textsf{#1}}}

\newcommand{\attr}[1]{\textsl{#1}}

\tikzset{
  cfbox/.style={rounded corners=2.5pt, text=cfblue!60!black, fill=cfblue!8, font=\footnotesize, inner sep=2pt},
  egbox/.style={rounded corners=2.5pt, text=crimson!85!black, fill=crimson!8, font=\footnotesize, inner sep=2pt},
}
\DeclareRobustCommand{\cfg}[1]{\tikz[baseline=(cfgn.base)]{\node[cfbox](cfgn){\ensuremath{#1}};}}
\DeclareRobustCommand{\eg}[1]{\tikz[baseline=(egn.base)]{\node[egbox](egn){\ensuremath{#1}};}}

\title{Data-Aware Inductive Miner\\(Extended Version)}
\author{Margarida Ferreira\textsuperscript{1,2} \quad In\^es Lynce\textsuperscript{2} \quad Ruben Martins\textsuperscript{1} \quad Alessandro Gianola\textsuperscript{2}\\[6pt]
{\normalsize \textsuperscript{1}Carnegie Mellon University, Pittsburgh, USA}\\
{\normalsize \textsuperscript{2}INESC-ID/Instituto Superior T\'ecnico, Universidade de Lisboa, Portugal}}
\date{}

\usepackage[hidelinks]{hyperref}

\begin{document}

\maketitle

\begin{abstract}

Modeling and analyzing data-dependent dynamic systems is a fundamental problem in AI, with applications spanning planning, verification, business process management, and process mining. A central task in this setting is process discovery, which aims at automatically synthesizing symbolic process models from execution traces. Algorithms used in practice reconstruct control flow accurately but either ignore the data or fit data conditions to a control-flow structure fixed beforehand, so the data never influences which structure is discovered. We extend the Inductive Miner to discover Data Petri Nets (DPNs) from event logs that record data. We introduce data-aware process trees, which add two kinds of guards to process trees: execution guards, describing how each activity computes the values it writes from the values it reads, and control-flow guards, stating when each branch of a choice or loop is taken. The Data-Aware Inductive Miner (DAIM) requires every branch of a choice or loop cut to have a synthesized guard over the recorded data that clears an accuracy threshold, so the data can reject a decomposition that the activity ordering supports. A portfolio of SMT-based syntax-guided synthesis and decision-tree learning synthesizes the guards from examples, and DAIM records each guard's accuracy on the log. On three real-world logs, the best DAIM configuration per log matches or exceeds the fitness of expert-built DPNs, and its guards reduce decision ambiguity by $20\%$ on average. On a log of road traffic fines, DAIM rejects a choice that would let cases bypass the penalty decision, so its guard on adding a penalty applies to every case, whereas fitting guards after discovery keeps the choice and lets cases bypass the guard.


\end{abstract}

\section{Introduction}

\begin{figure*}[t]
\centering
\begin{minipage}[b]{0.36\textwidth}
\centering
\resizebox{\linewidth}{!}{%
\begingroup
\def\HD#1{\tikz\node[fill=steel,text=white,rounded corners=2pt,inner sep=2.5pt,font=\bfseries]{$\sigma_{#1}$};}%
\def\W#1{\textcolor{crimson!85!black}{$(#1)$}}%
\begin{tikzpicture}[
    trace/.style={rounded corners=4pt, draw=black!30, fill=white, align=left, inner sep=6pt, font=\footnotesize},
  ]
  \node[trace, anchor=north west] (s1) at (0,0) {%
    \HD{1}\\[3pt]
    \act{Login}\,\W{\attr{vip}{=}1,\attr{bal}{=}100}\\
    \act{Select}\\
    \act{Add}\,\W{\attr{tot}{=}80}\\
    \act{Discount}\,\W{\attr{tot}{=}64}\\
    \act{Check}\\
    \act{Ship}\,\W{\attr{status}{=}\text{``shipped''}}};

  \node[trace, anchor=north west] (s2) at ($(s1.south west)+(0,-2mm)$) {%
    \HD{2}\\[3pt]
    \act{Login}\,\W{\attr{vip}{=}0,\attr{bal}{=}90}\\
    \act{Select}\\
    \act{Add}\,\W{\attr{tot}{=}70}\\
    \act{NoDiscount}\\
    \act{Check}\\
    \act{Ship}\,\W{\attr{status}{=}\text{``shipped''}}};

  \node[trace, anchor=north west] (s3) at ($(s1.north east)+(2mm,0)$) {%
    \HD{3}\\[3pt]
    \act{Login}\,\W{\attr{vip}{=}1,\attr{bal}{=}50}\\
    \act{Select}\\
    \act{Add}\,\W{\attr{tot}{=}80}\\
    \act{Discount}\,\W{\attr{tot}{=}64}\\
    \act{Check}\\
    \act{Restart}\\
    \act{Select}\\
    \act{Add}\,\W{\attr{tot}{=}30}\\
    \act{Discount}\,\W{\attr{tot}{=}24}\\
    \act{Check}\\
    \act{Ship}\,\W{\attr{status}{=}\text{``shipped''}}};
\end{tikzpicture}%
\endgroup}\\[5pt]
\textbf{(a)} sample event log
\end{minipage}\hspace{5em}
\begin{minipage}[b]{0.42\textwidth}
\centering
\resizebox{\linewidth}{!}{%
\sffamily
\begin{tikzpicture}[
    >={Latex[length=1.5mm]},
    op/.style={circle, fill=steel, minimum size=7.5mm, inner sep=0pt, font=\large\bfseries\boldmath, text=white},
    leaf/.style={rounded corners=3pt, draw=black!30, fill=gray!6, align=center, inner sep=4pt, font=\small},
    e/.style={->, black!45, line width=0.5pt},
  ]
  \node[op]   (seqR) at (0,0)      {$\rightarrow$};
  \node[leaf] (login) at (-2.5,-1.2) {\act{Login}\\[2pt]\eg{\attr{vip}^{w}{=}? \land \attr{bal\,}^{w}{=}?}};
  \node[op]   (loop) at (0.5,-1.2)     {$\pmb{\circlearrowleft}$};
  \node[leaf] (ship) at (3.5,-1.2)   {\act{Ship}\\[2pt]\eg{\attr{status}^{w}{=}\text{``shipped''}}};

  \node[op]   (seqD) at (-1,-2.7)    {$\rightarrow$};
  \node[leaf] (restart) at (.8,-2.7){\act{Restart}};
  \node[leaf] (tau) at (3,-2.7)    {$\tau$};

  \node[leaf] (select) at (-3.5,-4.1)  {\act{Select}};
  \node[leaf] (add) at (-1.5,-4.1)     {\act{Add}\\[2pt]\eg{\attr{tot\,}^{w}{=}?}};
  \node[op]   (xor) at (0.5,-4.1)     {$\times$};
  \node[leaf] (check) at (2.5,-4.1)  {\act{Check}};

  \node[leaf] (disc) at (-1,-5.8)  {\act{Discount}\\[2pt]\eg{\attr{tot\,}^{w}{=}0.8\,\attr{tot\,}^{r}}};
  \node[leaf] (nodisc) at (2,-5.8){\act{NoDiscount}};

  \draw[e] (seqR) -- (login);
  \draw[e] (seqR) -- (loop);
  \draw[e] (seqR) -- (ship);

  \draw[e] (loop) -- (seqD);
  \draw[e] (loop) -- (restart) node[cfbox, pos=0.55]{$\attr{bal}<\attr{tot}$};
  \draw[e] (loop) -- (tau)     node[cfbox, pos=0.66]{$\attr{bal}\ge\attr{tot}$};

  \draw[e] (seqD) -- (select);
  \draw[e] (seqD) -- (add);
  \draw[e] (seqD) -- (xor);
  \draw[e] (seqD) -- (check);

  \draw[e] (xor) -- (disc)   node[cfbox, pos=0.4]{$\attr{vip}$};
  \draw[e] (xor) -- (nodisc) node[cfbox, pos=0.5]{$\neg\,\attr{vip}$};
\end{tikzpicture}}\\[5pt]
\textbf{(b)} data-aware process tree
\end{minipage}
\caption{Running example adapted from \citet{dmt-verification-2024}: (a) webshop traces with data and (b) the corresponding data-aware process tree with control-flow guards in blue and execution guards in red.}
\label{fig:running}
\end{figure*}

Reasoning about actions and change in dynamic systems is a central concern in AI \cite{McCarthy1963,Lifschitz98}. Many intelligent systems operate in environments where behavior unfolds over time and is continuously shaped by evolving information \cite{McCarthy1969-MCCSPP}. Across a wide range of AI domains, such systems cannot be described by the actions that occur and their ordering alone: their evolution is inseparable from the data they read, produce, and modify. Representing them requires states richer than finite propositional assignments, with variables over potentially unbounded domains and, consequently, infinite-state models \cite{FinkelSchnoebelen2001,BultanGerberPugh1997}. A transition may be enabled, for instance, only if a numerical threshold is met, an object satisfies a relational condition, or a previous action produced a particular value. We call these \emph{data-aware processes} \cite{CGM13}: their behavior emerges from the interaction between control flow and data, as data values enable actions, determine choices, and are transformed throughout an execution. Prominent examples arise in (Situation Calculus) action theories \cite{BaralG15,DeLP16}, relational and ontology-based planning \cite{FrancesG16a,BKKN22}, dynamic systems over databases and knowledge bases \cite{BCMD13,DHLV18}, and business process management \cite{Reichert12,Hull08,CGGMR19-bpm, Gianola23}.

Two complementary perspectives have emerged for analyzing data-aware processes. \emph{Model-driven} approaches assume an explicit formal representation of the system, i.e., its model, and reason about its possible executions, addressing tasks such as reachability analysis \cite{MasellisFGT22,CGGMR20,IJCAI2023}, temporal verification \cite{GiacomoMGMM14,dmt-verification-2024}, and compliance checking \cite{SadiqG15}. \emph{Data-driven} approaches instead start from observed executions to infer models or behavioral properties of the underlying system. Process mining \cite{process-mining-van-der-aalst-2016} is a prominent representative: it analyzes event logs recording executed activities, their ordering, and the associated data. Among its core tasks, \emph{process discovery} \cite{Aalst22a} synthesizes a symbolic process model directly from such observations, while \emph{conformance checking} \cite{CarmonaDSW18} detects deviations between observed and expected behavior.

Process discovery is now well established from a control-flow perspective: existing methods reconstruct choices, loops, concurrency, and ordering relations. Control flow alone, however, rarely governs a real-world process. Branching decisions may depend on values such as account balances, eligibility conditions, or risk scores, and activities may update data in ways that constrain later behavior. A model capturing only activity ordering can thus reproduce the observed traces without explaining why executions diverge or how the data state evolves. Data Petri Nets (DPNs) \cite{SidorovaST11} address this by extending Petri nets with variables and guards that represent both data transformations and data-dependent control-flow decisions. Automatically finding such models remains much harder.

Discovery approaches used in practice either disregard the data perspective \cite{AugustoEtAl2019} or reconstruct control flow and data conditions in two separate stages \cite{data-aware-process-mining-2013}, fixing the control-flow structure first and fitting data predicates to it afterwards. This separation prevents data from influencing structural decisions. A two-stage miner keeps a decomposition that the activity ordering supports, even if no predicate over the data can explain the branching that the decomposition implies. It also cannot act when the data fails to justify a decision. With the structure already fixed, a choice point where the data cannot explain which branch a case takes receives either a poorly fitting predicate or none, and the structure that created the choice stays in the model. We address this gap with the \emph{Data-Aware Inductive Miner} (DAIM), to our knowledge the first method to discover, in a single pass, both the guards that govern data-dependent choices and the execution guards that describe how activities transform data. DAIM extends the Inductive Miner (IM) \cite{inductive-miner-2013}, which recursively partitions an event log by \emph{cuts} that split its activities into branches, and makes a cut's admissibility depend on the data: it accepts a candidate cut only when it can synthesize conditions over the observed data state that separate the traces assigned to its branches. Data can thus invalidate a decomposition that control-flow evidence alone would accept, so control flow and its guards are discovered together in a single recursion.

\begin{example}[Running example]\label{ex:running}
We use a webshop adapted from \citet{dmt-verification-2024} throughout the paper. A customer logs in, and the system records whether they are a VIP and their account balance. The customer then assembles an order whose total is computed, and receives a 20\% discount if they are a VIP. If the balance covers the total, the order ships; otherwise the customer restarts with a smaller order. Figure~\ref{fig:running}(a) shows three traces of this process. In $\sigma_1$, a VIP customer with balance 100 assembles an order totaling 80, the \act{Discount} activity rewrites the total to 64, the check passes, and the order ships. In $\sigma_2$, a non-VIP customer takes the \act{NoDiscount} branch instead, and their total is left untouched. In $\sigma_3$, the same VIP discount is applied, but the discounted total of 64 still exceeds the balance of 50, so the customer restarts, assembles a smaller order, and succeeds on the second attempt. The data shapes this process in two ways. It decides the control flow, since \attr{vip} selects the discount branch and the comparison of \attr{bal} against \attr{tot} decides whether the loop repeats, and \act{Discount} computes the value it writes, always $80\%$ of the total it read. A control-flow miner discovers the skeleton of Figure~\ref{fig:running}(b) without its guards. That model accepts every observed trace, but it cannot say why $\sigma_1$ took the discount and $\sigma_2$ did not, when the loop ends, or that \act{Discount} computes anything at all.
\end{example}

To represent the discovered models, we introduce \emph{Data-Aware Process Trees} (DAPTs), an extension of process trees \cite{process-trees-2012} equipped with two forms of symbolic annotation. \emph{Execution guards} (e-guards), attached to activities, describe how an activity transforms the data available when it runs, and \emph{control-flow guards} (cf-guards), attached to the branches of choice and loop operators, characterize the conditions under which each branch is taken. Figure~\ref{fig:running}(b) shows the DAPT of the webshop, with cf-guards on the discount choice and the loop, and e-guards on the activities that write data. DAPTs therefore capture both the evolution of data and its influence on control-flow decisions. As with standard process trees, they are block-structured by construction and inherit the corresponding structural guarantees of IM, and translate directly into DPNs that existing data-aware conformance and verification tooling can consume.



We formulate guard inference as synthesis from examples. Each recursive decomposition of the log induces labeled examples for the conditions to be learned, namely input--output pairs for the data an activity transforms, and positive and negative examples for branch selection. DAIM solves these with a portfolio combining SyGuS- and SMT-based synthesis, extensible to richer background theories \cite{BarrettFontaineTinelliSMTLIB27}, and decision-tree learning. DAIM validates every candidate against the examples, so a guard's accuracy is always known: the portfolio returns a perfectly accurate guard whenever one exists in its language and the budget suffices to find it, and otherwise the most accurate candidate above a minimum quality threshold.

We evaluate this instantiation as a proof of concept on real-world event logs, comparing the discovered DPNs with expert-designed models using established data-aware conformance measures. The resulting models are compact and block-structured, match or exceed the fitness of the manually constructed models on all three datasets, and reduce decision ambiguity with almost no loss in fitness. We also test the coupling itself, running the same miner in decoupled fashion as a controlled baseline: on real logs the two modes are close on fitness, coupled leads on Sepsis, and each is more precise on different logs. Coupling also lets the data choose the structure. On Road Traffic Fine, the coupled miner finds a structure in which every case meets the guard on adding a penalty, whereas the decoupled structure lets cases skip it. We additionally conduct an ablation study of the synthesis portfolio, comparing the alternative strategies in terms of accuracy, guard complexity, and reliability.

In summary, this paper makes the following contributions.
\begin{itemize}
    \item We introduce DAPTs, an extension of process trees in which execution guards describe how activities transform data, and control-flow guards the conditions that govern choices. The extension is a modeling contribution in its own right: it gives inductive mining a native data-aware target, block-structured by construction and directly translatable to Data Petri Nets.
    \item We present DAIM, to our knowledge the first process discovery method in which the data can invalidate a structural decomposition: it discovers control flow and guards together in one recursion, and it rejects a cut that no synthesizable condition can explain rather than patching it afterwards.
    \item We instantiate guard synthesis as a portfolio of syntax-guided synthesis and decision-tree learning with a known accuracy for every guard produced, and we evaluate the resulting system on real-world event logs against expert-designed models, matching or exceeding their fitness while reducing decision ambiguity.
\end{itemize}

\subsubsection{Related Work}

DPNs are among the most widely used models for data-aware processes and have been particularly successful in conformance checking, with approaches based on A* search \cite{balanced-multiperspective-2016} and SMT solving \cite{cocomot-bpm}. In process discovery, the goal is to derive a process model from an event log~\citep{alpha-miner-2004,split-miner-2019}. We extend the Inductive Miner~\citep{inductive-miner-2013} and its noise-tolerant variant IMf~\citep{inductive-miner-infrequent-2013}, whose edge filter we reuse; like all control-flow miners, these reconstruct control flow but leave the data perspective unmodeled. The following lines of work add the data perspective in different ways.

Much of the work bringing data to process mining keeps the two perspectives in separate stages. One family fixes the control-flow model and learns data conditions at its choice points: decision mining frames each choice as a classification problem~\citep{decision-mining-2006}, later relaxed to overlapping rules~\citep{decision-mining-revisited-2016} and predicates over latent variables~\citep{branching-conditions-2013}, or extracted as a standalone decision model~\citep{dmn-discovery-2016}. A second family runs discovery and data analysis as consecutive passes, using case data to select control-flow paths~\citep{data-driven-discovery-2017} or correlating attributes with behavior for prediction and clustering~\citep{general-framework-2016}. A few methods instead couple them during discovery. \citet{context-aware-process-trees-2022} extend the inductive miner so that context data, learned without supervision, can override a control-flow cut and give operators data semantics, and \citet{guarded-process-trees-2025} enhance it with guards over activity-occurrence counts. DAIM differs by synthesizing \emph{symbolic} guards from examples, admitting a data-dependent cut only when a predicate separates its branches, and discovering execution guards for how activities transform data. Our implementation additionally provides the staged design as a mode of the same system, fitting guards onto a fixed structure by replay, so the two can be compared with all synthesis machinery held equal (\S\ref{sec:eval}).



\section{Preliminaries}

\subsection{Event Logs with Data}

An event log records the executions of a business process~\citep{process-mining-van-der-aalst-2016}. Each execution produces a trace: a sequence of events, where each event corresponds to the execution of an activity and carries the data attributes written during that execution. The formalism for logs with data is adapted from~\citet{data-aware-process-mining-2013}. We fix a universe of attributes $\mathcal{A}$ and a universe of attribute values $U$, and let $U_\bot = U \cup \{\bot\}$, where $\bot$ denotes an undefined, not-yet-written value. Every event records at least the attribute $\textit{act} \in \mathcal{A}$, whose value is the name of the executed activity.


\begin{definition}[Event log]
An \emph{event log} $L$ is a multiset of traces, where each trace $\sigma = \langle e_1, \ldots, e_n \rangle \in L$ is the sequence of events of a single process execution, and $E_L = \{e \mid \exists\,\sigma \in L,\; e \in \sigma\}$ is the set of all events in $L$. The attribute values written by events are given by a partial function $\# : E_L \to (\mathcal{A} \not\to U)$, where $\#_v(e)$ denotes the value event $e$ writes for attribute $v \in \mathcal{A}$. The activity that produced $e$ is $\#_{\textit{act}}(e)$, and $\Sigma_L = \{\#_{\textit{act}}(e) \mid e \in E_L\}$ is the set of activities in $L$.
\end{definition}

\begin{definition}[Written attributes]
The set of attributes written by an event $e$, excluding the activity name, is $W(e) = \mathrm{dom}(\#(e)) \setminus \{\textit{act}\}$. The set of attributes written by an activity $a \in \Sigma_L$ is $W(a) = \bigcup_{e \in E_a} W(e)$, where $E_a = \{e \in E_L \mid \#_{\textit{act}}(e) = a\}$ is the set of events that execute~$a$.
\end{definition}

Real logs frequently record an attribute on some occurrences of an activity and omit it on others, so an activity's occurrences need not all write the same attributes.

Attribute values persist across a trace until overwritten, so the values visible to an event accumulate all writes that precede it.

\begin{definition}[Previous values]
Given a trace $\sigma=\langle e_1, \ldots, e_n \rangle$, the \emph{read state} $\textit{prev}(e_i) : \mathcal{A} \to U_\bot$ gives each attribute the value written for it by the latest earlier event that writes it, and $\bot$ if no earlier event does:
\[
\textit{prev}(e_i)(v) =
\begin{cases}
\#_v(e_{\max K}) & \text{if } K \neq \emptyset,\\
\bot & \text{otherwise,}
\end{cases}
\]
where $K = \{k < i \mid v \in W(e_k)\}$.
\end{definition}

For an event $e$ and an attribute $v \in \mathcal{A}$, we distinguish two values: the \emph{written value} $v^w = \#_v(e)$, defined when $v \in W(e)$, and the \emph{read value} $v^r = \textit{prev}(e)(v) \in U_\bot$. For example, in trace $\sigma_1$ of the running example (Figure~\ref{fig:running}) the \act{Check} event reads $\attr{bal}^r = 100$ and $\attr{tot}^r = 64$, written by the earlier \act{Login} and \act{Discount} events, and itself writes nothing, whereas the \act{Discount} event has written value $\attr{tot}^w = 64$ and read value $\attr{tot}^r = 80$.

\subsection{Process Trees and Inductive Miner}

The inductive miner~\citep{inductive-miner-2013} represents discovered processes as \emph{process trees}~\citep{process-trees-2012}: a block-structured, and hence sound by construction, class of process models. Let $\tau \notin \Sigma_L$ denote the \emph{silent activity}, which produces no recorded event.

\begin{definition}[Process tree]
A process tree is a rooted tree whose leaves are activities and whose internal nodes are control-flow operators that compose the behaviors of their subtrees. A \emph{process tree} over a set of activities $\Sigma$ is defined inductively:
\begin{itemize}
    \item a leaf $a$ is a process tree, for any $a \in \Sigma \cup \{\tau\}$; and
    \item $\oplus(Q_1, \ldots, Q_n)$ is a process tree, for process (sub)trees $Q_1, \ldots, Q_n$ and an operator $\oplus \in \{\rightarrow, \times, \wedge, \circlearrowleft\}$, with $n \geq 2$ children.
\end{itemize}
\end{definition}

A process tree describes a set of possible process behaviors according to its operators. A leaf $a \in \Sigma$ produces the single-event trace $\langle a \rangle$, and $\tau$ produces the empty trace. The operators combine the traces of their children $Q_1, \ldots, Q_n$ as follows:
\begin{itemize}
    \item \emph{Sequence} $\rightarrow(Q_1, ..., Q_n)$ executes $Q_1, ..., Q_n$ in order;
    \item \emph{Exclusive choice} $\times(Q_1, ..., Q_n)$ executes exactly one of $Q_1, ..., Q_n$;
    \item \emph{Parallel} $\wedge(Q_1, ..., Q_n)$ executes all children in any order, possibly interleaved; and
    \item \emph{Redo-loop} $\circlearrowleft(Q_1, \ldots, Q_n)$ executes its first child $Q_1$ once and then repeatedly either executes one of $Q_2, \ldots, Q_{n-1}$ followed by another $Q_1$, or exits through its last child $Q_n$, which is always silent and which we write $\tau_\omega$.
\end{itemize}

\section{Data-Aware Process Trees (DAPTs)}
\label{sec:dapts}


To extend inductive mining to data-rich event logs, we introduce \emph{data-aware process trees} (DAPTs): process trees~\citep{process-trees-2012} annotated with guards over the process attributes, so that a single model captures both the control flow and the data conditions that govern it. A guard is a Boolean expression over the read values $v^r$ and written values $v^w$ defined above. Two kinds of guards attach to a DAPT, both illustrated on the running example in Figure~\ref{fig:running}.

\paragraph{Execution guards (e-guards).}
A leaf carries an execution guard (e-guard) if its activity writes data attributes. The e-guard relates the values the activity writes to the values it read on entry: it is a conjunction of one \emph{write clause} per attribute $v \in W(a)$, and the body of each clause takes one of three forms. A \emph{constant} clause \eg{v^w = c} states that the activity writes the same value every time, as \act{Ship} does with \eg{\attr{status}^{w} = \text{``shipped''}}. A \emph{functional} clause \eg{v^w = f_v(\textit{prev})} states that the written value is a function of the data state read on entry, as in the discounted total \eg{\attr{tot}^{w} = 0.8\,\attr{tot}^{r}} on \act{Discount}. An \emph{unconstrained} clause \eg{v^w = {?}} records that $v$ is written without constraining the value, as on \act{Login} and \act{Add}, whose written values originate outside the process. \S\ref{sec:synthesis} shows how DAIM discovers each form.

\paragraph{Control-flow guards (cf-guards).}
Edges below the data-dependent operators (exclusive choice $\times$ and redo loop $\circlearrowleft$) carry control-flow guards (cf-guards), Boolean expressions over read values only, describing the data-driven decision of which branch to take. In the running example, the discount choice is governed by \attr{vip}: the \act{Discount} edge carries \cfg{\attr{vip}} and the \act{NoDiscount} edge carries \cfg{\neg\,\attr{vip}}.

\paragraph{Operators.}
Sequence and parallel nodes make no data-driven choices; they carry no cf-guards, and their semantics coincide with those of ordinary process trees. An exclusive-choice node with $n$ branches carries one cf-guard $g^i_\times$ per branch, $i \in \{1, \ldots, n\}$. A redo-loop node always executes its first branch, which carries no guard. After each execution of the first branch, it chooses either one of its redo branches, after which the first branch runs again, or the silent exit branch $\tau_\omega$. These choices are guarded by $g^i_{\circlearrowleft}$ for the redo branches, $i \in \{2, \ldots, n-1\}$, and by $g^\omega_{\circlearrowleft}$ for the exit. In Figure~\ref{fig:running} the redo branch carries \cfg{\attr{bal} < \attr{tot}} and the exit carries \cfg{\attr{bal} \ge \attr{tot}}.

\begin{definition}[Well-formed DAPT]
A DAPT is \emph{well-formed} if, at every exclusive-choice node, with branch guards $g^1, \ldots, g^n$, and at every redo-loop node, with the guards $g^2, \ldots, g^{n-1}$ of its redo branches and the guard $g^\omega$ of its exit, the guards are \emph{complete}, meaning $\bigvee_i g^i$ is valid, so some branch is always enabled, and \emph{mutually exclusive}, meaning $g^i \wedge g^j$ is unsatisfiable for $i \neq j$, so the enabled branch is~unique.
\end{definition}


\section{Data-Aware Inductive Miner}
\label{sec:daim}

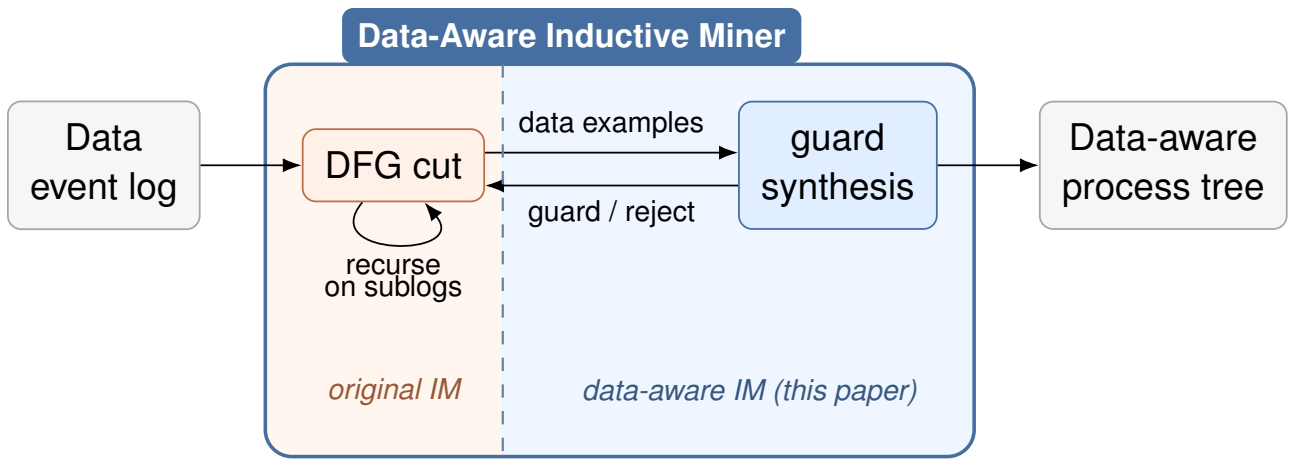
\begin{figure}[t]
\centering
\resizebox{\linewidth}{!}{%
\sffamily
\begin{tikzpicture}[
    >={Latex[length=1.5mm]},
    box/.style={rounded corners=3pt, draw=black!35, align=center, inner sep=5pt, font=\small, fill=gray!7},
    cutbox/.style={box, fill=seashell, draw=clay},
    pbebox/.style={box, fill=aliceblue, draw=steel},
    lbl/.style={font=\scriptsize},
  ]
  \node[box] (log) {Data \\ event log};
  \node[cutbox, right=8mm of log] (cut) {DFG cut};
  \node[pbebox, right=20mm of cut] (pbe) {guard\\synthesis};
  \node[box, right=8mm of pbe] (dapt) {Data-aware\\process tree};

  \coordinate (sx) at ($(cut.east)+(1.4mm,0)$);

  \coordinate (yLab) at ($(cut.south)+(0,-15mm)$);
  \coordinate (yArr) at ($(cut.south)+(0,-14mm)$);
  \node[font=\scriptsize\slshape, text=clay!80!black]  (imlabel) at (cut.south |- yLab) {original IM};
  \node[font=\scriptsize\slshape, text=steel!80!black] (dalabel) at ($(pbe.south |- yLab)+(-7mm,0)$) {data-aware IM (this paper)};

  \begin{scope}[on background layer]
    \node[draw=none, fill=none, rounded corners=6pt,
          inner sep=8pt, fit=(cut)(pbe)(imlabel)(dalabel)] (daim) {};
    \begin{scope}
      \clip[rounded corners=6pt] (daim.south west) rectangle (daim.north east);
      \fill[seashell!65]  (daim.south west) rectangle (sx |- daim.north);
      \fill[aliceblue!50] (sx |- daim.south) rectangle (daim.north east);
    \end{scope}
    \draw[steel, line width=0.8pt, rounded corners=6pt] (daim.south west) rectangle (daim.north east);
  \end{scope}

  \draw[->] (log) -- (cut);
  \draw[->] ([yshift=1mm]cut.east) -- ([yshift=1mm]pbe.west) node[lbl, midway, above]{data examples};
  \draw[->] ([yshift=-1.6mm]pbe.west) -- ([yshift=-1.6mm]cut.east) node[lbl, midway, below]{guard / reject};
  \draw[->] (cut) to[out=230,in=310,looseness=3] node[lbl, below, align=center]{recurse\\[-3pt] on sublogs} (cut);
  \draw[->] (pbe) -- (dapt);

  \draw[dashed, steel!85, line width=0.5pt] (sx |- daim.north) -- (sx |- daim.south);


  \node[anchor=south west, fill=steel, text=white, font=\footnotesize\bfseries,
        rounded corners=2.5pt, inner sep=3.5pt] at ([xshift=6mm]daim.north west)
        {Data-Aware Inductive Miner};
\end{tikzpicture}}
\caption{Our miner builds a data-aware process tree by recursing on the event log: at each step it searches the DFG for a cut and, for data-dependent cuts, synthesizes each branch's guard by programming by example. The miner rejects a cut when synthesis finds no acceptable guard for one of its branches.}
\label{fig:system}
\end{figure}

The inductive miner discovers a process model by recursion on the event log~\citep{inductive-miner-2013,process-mining-van-der-aalst-2016}. At each step it builds the DFG of the log, searches for a \emph{cut} that partitions the activities into groups related by one of the four operators, splits the log into one sublog per group, and recurses on each sublog; the recursion bottoms out at logs over a single activity, which become leaves. We keep this control-flow skeleton unchanged and make the miner data-aware in two places: (1) the exclusive-choice and redo-loop cuts become \emph{data-dependent}: the miner admits them only when a predicate over the data state, the cf-guard, can explain the branch each trace takes; and (2) each leaf gains an e-guard synthesized from the data (Figure~\ref{fig:system}). Because only the admissibility of a cut changes, not how cuts are searched, DAIM applies to any Inductive Miner variant based on recursive DFG cuts, such as IMf. The result is a DAPT, directly translatable to a DPN.

\paragraph{Directly-follows graph.}
Given a log $L$, its DFG is $G(L) = (\Sigma_L, \mapsto_L, \Sigma_L^{\textit{start}}, \Sigma_L^{\textit{end}})$, where $a \mapsto_L b$ holds iff some trace contains $a$ immediately followed by $b$, and $\Sigma_L^{\textit{start}}$ (resp.\ $\Sigma_L^{\textit{end}}$) is the set of activities that appear first (resp.\ last) in some~trace. 

\begin{definition}[Cut]
A \emph{cut} of $G(L)$ is a tuple $(\oplus, \Sigma_1, \ldots, \Sigma_n)$ with $\oplus \in \{\rightarrow, \wedge, \times, \circlearrowleft\}$ and $n \geq 2$, where $\Sigma_1, \ldots, \Sigma_n$ is a partition of $\Sigma_L$ into pairwise-disjoint, non-empty sets satisfying the operator-specific conditions below. Each cut induces a split of $L$ into $n$ sublogs $L_1, \ldots, L_n$, on which the miner~recurses.
\end{definition}

\paragraph{Data-Independent vs. Data-Dependent Cuts}

The sequence ($\rightarrow$) and parallel ($\wedge$) cuts involve no data-driven choice, so they are identical to the original inductive miner. 


The exclusive-choice ($\times$) and redo-loop ($\circlearrowleft$) cuts encode choices, and in a data-aware log the data state at the point of decision governs those choices. We therefore strengthen IM's cut conditions to require a predicate that reproduces each choice. Predicates are functions of the read state, $p : (\mathcal{A} \to U_\bot) \to \mathbb{B}$, and apply at the first event of the (sub)trace where the choice is made. For a trace $\sigma$ we write $\hat{\sigma} = \textit{prev}(\textit{first}(\sigma))$ for that read state, where $\textit{first}(\sigma)$ denotes the first event of $\sigma$. Every event in a sublog keeps the read state it had in the original trace, so $\textit{prev}$ is evaluated on the unprojected trace even after earlier events have been projected away. An empty trace in a sublog keeps the read state at the point where it was split off.

Since each trace follows exactly one branch, the log splits into a partition by whole traces, $L_i = \{\sigma \in L \mid \exists e \in \sigma,\; \#_{\textit{act}}(e) \in \Sigma_i\}$.

\begin{definition}[Exclusive-choice cut]
A cut $(\times, \Sigma_1, \ldots, \Sigma_n)$, inducing sublogs $L_1, \ldots, L_n$, is an \emph{exclusive-choice cut} if
\begin{enumerate}
    \item the branches are mutually exclusive,
    \[
    \forall i \neq j,\ \forall a \in \Sigma_i,\ \forall b \in \Sigma_j:\ a \not\mapsto_L b; \quad\text{and}
    \]
    \item each branch is separable by a data predicate,
    \[
    \begin{aligned}
    \forall i\ \exists\, p_i \ \text{s.t.}\ &\Bigl(\,\forall \sigma \in L_i:\, p_i(\hat{\sigma})\Bigr) \\
    &\wedge \Bigl(\,\forall j \neq i,\ \forall \rho \in L_j:\, \neg\, p_i(\hat{\rho})\Bigr).
    \end{aligned}
    \]
\end{enumerate}
\end{definition}

\begin{figure}[t]
\centering
\resizebox{\linewidth}{!}{%
\sffamily
\begin{tikzpicture}[
    >={Latex[length=1.5mm]},
    panel/.style={rounded corners=4pt, draw=black!30, fill=gray!4, align=left, inner sep=7pt, font=\small},
    tab/.style={anchor=south west, fill=steel, text=white, font=\footnotesize\bfseries, rounded corners=2pt, inner sep=2.5pt},
    tt/.style={rounded corners=2.5pt, draw, font=\small, inner sep=3.5pt, fill=white},
    disc/.style={tt, draw=cfblue!70!black, text=cfblue!70!black},
    nod/.style={tt, draw=crimson!80!black, text=crimson!80!black},
    pbe/.style={rounded corners=3pt, draw=black!35, fill=gray!5, align=left, font=\footnotesize, inner sep=4pt},
    ar/.style={->, black!55},
  ]
  \node[panel, anchor=west] (log) at (0,0) {%
    \setlength{\tabcolsep}{2.5pt}\renewcommand{\arraystretch}{1.15}%
    \begin{tabular}{@{}c c c @{\quad} l@{}}
      $\attr{vip}$ & $\attr{bal}$ & $\attr{tot}$ & branch\\
      \midrule
      $1$ & $100$ & $80$ & \textcolor{cfblue!70!black}{\act{Discount}}\\
      $0$ & $90$  & $70$ & \textcolor{crimson!80!black}{\act{NoDiscount}}\\
      $1$ & $50$  & $80$ & \textcolor{cfblue!70!black}{\act{Discount}}\\
      $1$ & $50$  & $30$ & \textcolor{cfblue!70!black}{\act{Discount}}\\
    \end{tabular}};
  \node[tab] at ([xshift=4mm]log.north west) {sublog at the choice};

  \node[disc] (D) at ($(log.east)+(2.2cm, 1.1cm)$) {\act{Discount}};
  \node[nod]  (N) at ($(log.east)+(2.2cm,-1.25cm)$) {\act{NoDiscount}};

  \draw[ar] (log.east) to[out=22,in=180] (D.west);
  \draw[ar] (log.east) to[out=-22,in=180] (N.west);

  \node[rounded corners=3pt, align=left,
        font=\scriptsize\slshape, text=black!75, inner sep=3pt]
        (xcut) at ($(log.east)+(.9cm,0)$) {$\times$-cut of\\the DFG};

  \node[pbe, right=6mm of D] (pD) {%
    $\begin{array}{@{}r@{}l@{}r@{}l@{}r@{}l@{}r@{}l@{}}
          & g_1(\attr{vip}{=} & 1 & ,\,\attr{bal}{=} & 100 & ,\,\attr{tot}{=} & 80 & )\\
     \neg & g_1(\attr{vip}{=} & 0 & ,\,\attr{bal}{=} &  90 & ,\,\attr{tot}{=} & 70 & )\\
          & g_1(\attr{vip}{=} & 1 & ,\,\attr{bal}{=} &  50 & ,\,\attr{tot}{=} & 80 & )\\
          & g_1(\attr{vip}{=} & 1 & ,\,\attr{bal}{=} &  50 & ,\,\attr{tot}{=} & 30 & )\\[2pt]
     \multicolumn{8}{r}{\Rightarrow\ \text{find } g_1}
    \end{array}$};
  \node[pbe, right=4mm of N] (pN) {%
    $\begin{array}{@{}r@{}l@{}r@{}l@{}r@{}l@{}r@{}l@{}}
     \neg & g_2(\attr{vip}{=} & 1 & ,\,\attr{bal}{=} & 100 & ,\,\attr{tot}{=} & 80 & )\\
          & g_2(\attr{vip}{=} & 0 & ,\,\attr{bal}{=} &  90 & ,\,\attr{tot}{=} & 70 & )\\
     \neg & g_2(\attr{vip}{=} & 1 & ,\,\attr{bal}{=} &  50 & ,\,\attr{tot}{=} & 80 & )\\
     \neg & g_2(\attr{vip}{=} & 1 & ,\,\attr{bal}{=} &  50 & ,\,\attr{tot}{=} & 30 & )\\[2pt]
     \multicolumn{8}{r}{\Rightarrow\ \text{find } g_2}
    \end{array}$};
  \draw[ar] (D) -- (pD);
  \draw[ar] (N) -- (pN);

  \node[right=4mm of pD] (gD) {\cfg{\attr{vip}}};
  \node[right=4mm of pN] (gN) {\cfg{\neg\,\attr{vip}}};
  \draw[ar] (pD) -- (gD);
  \draw[ar] (pN) -- (gN);
\end{tikzpicture}}
\caption{A data-dependent exclusive-choice cut on the running example. Each branch yields one programming-by-example problem over the read states of its traces; the synthesized predicates separate the branches, so the miner admits the cut.}
\label{fig:cut}
\end{figure}
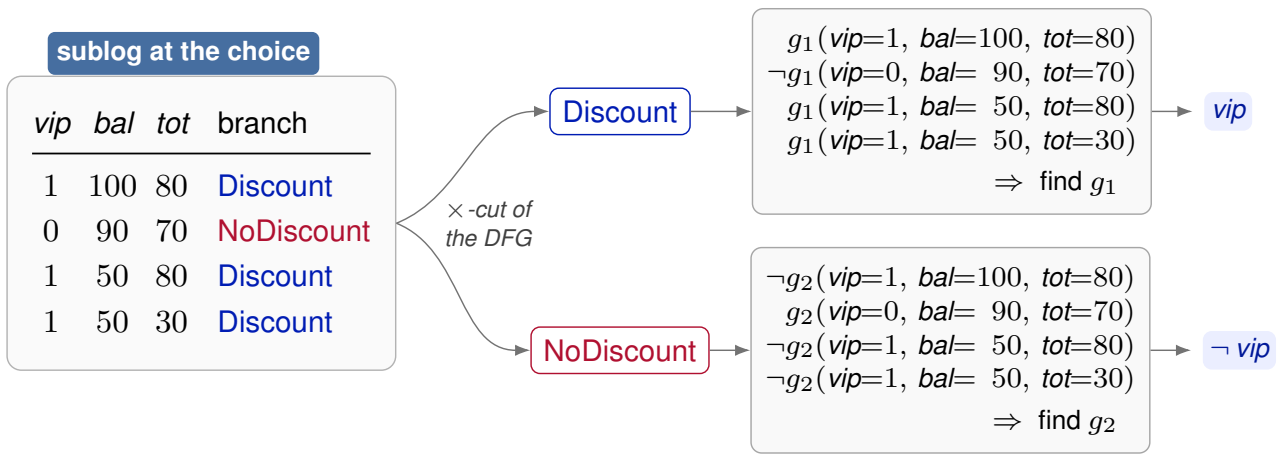

Figure~\ref{fig:cut} shows condition~2 on the running example: the cut is admitted as a valid exclusive-choice cut because \cfg{\attr{vip}} holds on the read state of every \act{Discount} trace and fails on every other. Had the log contained VIP customers on both branches, no such predicate would exist, and the miner would reject the cut. The cf-guard of branch~$i$ is derived from $p_i$~(\S\ref{sec:synthesis}).

The synthesized predicates are per-branch objects, so the resulting DAPT is not automatically well-formed: its guards need not be complete and mutually exclusive at each node (\S\ref{sec:dapts}). Using $p_i$ as the cf-guard of branch~$i$ separates every read state observed in the log, but not necessarily all possible states. A theorem-prover check can restore well-formedness over the full data domain. If the check fails, one guard is replaced by the negation of the disjunction of the others, $\neg \bigvee_{j \neq i} p_j$.

\paragraph{The strict model and the implementation.}
The cut conditions above form a strict model, in which a data-dependent cut requires predicates that separate its branches perfectly. When such a predicate exists in the guard language, the synthesis procedure of \S\ref{sec:synthesis} returns it, since it is complete for that language up to its time budgets, and the discovered guards are then exact. When none exists, the implementation relaxes the model. It admits the cut with the most accurate guard that synthesis produces, provided that guard clears the quality gates of \S\ref{sec:synthesis}, and rejects the cut otherwise. The implementation relaxes the model in one more case: a data-dependent cut whose examples carry no attributes is admitted with \cfg{\textit{true}} guards, since there is no data to judge it on.

The redo-loop cut $(\circlearrowleft, \Sigma_1, \ldots, \Sigma_n)$ designates $\Sigma_1$ as the ``do'' body and $\Sigma_2, \ldots, \Sigma_n$ as ``redo'' branches, subject to the same structural conditions as the original miner (all start and end activities lie in the do body, and redo branches are entered and left only at those activities). The log is split by unfolding each trace into per-iteration subtraces and projecting them onto the do body ($L_1$), each redo branch ($L_i$), and a termination marker $\omega$ ($L_\omega$). As with the exclusive choice, we require a \emph{redo-selection predicate} $p_i$ per redo branch and a \emph{termination predicate} $p_\omega$, each separating the traces that make that choice on the read state $\hat{\sigma}$.
In the running example, the redo-loop cut has do body \(\{\act{Select}, \act{Add}, \act{Discount}, \act{NoDiscount}, \act{Check}\}\) and one redo branch $\{\act{Restart}\}$, with termination predicate \cfg{\attr{bal} \ge \attr{tot}} and redo-selection predicate \cfg{\attr{bal} < \attr{tot}}. We give the full structural conditions and log split in Appendix~\ref{app:redo-loop}.

\subsubsection{Leaf Nodes and Execution Guards}

The recursion stops when the log contains at most one activity. If every trace is empty, the result is $\tau$, and if every trace is $\langle a \rangle$, it is the leaf $a$. Otherwise $a$ is optional or repeated, and the miner emits the corresponding block: $\times(a, \tau)$ when each trace is $\langle a \rangle$ or empty, $\circlearrowleft(a, \tau, \tau_\omega)$ when $a$ occurs in every trace and repeats in some, and $\circlearrowleft(\tau, a, \tau_\omega)$ when it may occur any number of times, including zero. These blocks contain choices, so the miner synthesizes a guard for each branch, from examples built as for the redo-loop cut. No simpler construction remains to fall back to, so a branch with no synthesizable guard keeps \cfg{\textit{true}} instead of rejecting the block.

At each leaf $a$, the miner builds the leaf's e-guard (\S\ref{sec:dapts}), with one write clause for each attribute $v$ that $a$ writes in the log. If every occurrence of $a$ writes $v$, the clause is an \emph{obligation}, and every execution of $a$ must write $v$. If only some occurrences write $v$, the clause is \emph{optional}: it constrains the value only in the executions that write $v$, and an execution that leaves $v$ unwritten also satisfies it. To choose the body of each clause, the miner tries the three forms in order, on the occurrences of $a$ that write $v$. If they all write the same value $c$, the body is the constant \eg{v^w = c}, and no synthesis runs. Otherwise DAIM synthesizes a function $f_v : (\mathcal{A} \to U_\bot) \to U$ that computes the written value from the read state, $f_v(\textit{prev}(e)) = \#_v(e)$, and keeps it only if it reproduces every observed write. If synthesis finds no such function, the body is the unconstrained \eg{v^w = {?}}; an optional clause with an unconstrained body allows every execution of $a$, so the miner leaves it out of the e-guard. Unlike a cf-guard, an e-guard never changes the structure of the tree: a cf-guard that cannot be synthesized can make the miner reject a candidate cut, but a write clause that cannot be synthesized only becomes unconstrained.

When no cut applies, the miner tries the fall-throughs of the Inductive Miner framework \cite{robust-process-mining-2022}, in order. \emph{Activity once per trace} applies when some activity $a$ occurs exactly once in every trace and returns $\wedge(a, Q)$, where $Q$ is discovered from the log without $a$. \emph{Activity concurrent} returns the same construction for an activity whose removal lets some cut apply to the rest of the log. The \emph{strict tau loop} splits each trace wherever an end activity is directly followed by a start activity, and the \emph{tau loop} splits it before every occurrence of a start activity that is not the trace's first event. Both return $\circlearrowleft(Q, \tau, \tau_\omega)$, where $Q$ is discovered from the pieces. A parallel block makes no choice, so the first two fall-throughs need no guards. A tau loop chooses after every iteration between repeating and exiting, so the miner synthesizes a redo-selection and a termination predicate for it, as for a redo-loop cut, and, as for the flower model below, a branch with no synthesizable guard keeps \cfg{\textit{true}}. The framework's remaining fall-through, $\times(\tau, Q)$ for a log with empty traces, is tried before the cuts, as an exclusive choice whose silent branch takes the empty traces; its two branches are guarded like those of any exclusive-choice cut.

When no fall-through applies either, the miner falls back to a \emph{flower model}, the redo-loop $\circlearrowleft(\tau, a_1, \ldots, a_n, \tau_\omega)$. Its do body is silent, each remaining activity is its own redo branch, and its last branch $\tau_\omega$ is the silent exit taken when the loop terminates. It admits any ordering of the remaining activities. The miner builds the flower's sublogs exactly as for a redo-loop cut and synthesizes guards over them as usual: a redo-selection predicate per activity branch and a termination predicate on the exit. As for the base cases, a branch of the flower with no synthesizable guard keeps \cfg{\textit{true}}.

Example-guided synthesis, described next, yields both the branch predicates of the data-dependent cuts and the leaf functions $f_v$.

\subsubsection{From DAPTs to DPNs}

The discovered DAPT is finally translated into a DPN~\citep{balanced-multiperspective-2016} (Appendix~\ref{app:dpn}). Each operator node is expanded into its standard block-structured Petri-net pattern~\citep{inductive-miner-2013}, and each leaf activity becomes a transition carrying its e-guard as a write annotation. The cf-guards on the branches of exclusive-choice and redo-loop nodes become preconditions on the first transition of each branch.


\section{Synthesis}
\label{sec:synthesis}

To produce a complete model, DAIM requires the synthesis of cf-guards for the data-dependent cuts and e-guards for the leaves. We represent both as programming-by-example (PBE) problems~\citep{flashfill-2011,program-synthesis-survey-2017}: given input--output examples $E = \{(x_1, y_1), \ldots, (x_m, y_m)\}$, find an expression $g$ with $g(x_j)=y_j$ for every (ideally, or otherwise most) $(x_j, y_j) \in E$.
For both guard types, the inputs in the PBE problem are the read state $\textit{prev}(\cdot)$ observed before the execution point, and the output is either a Boolean branching condition, for cf-guards, or the value of a written attribute, for e-guards.

\begin{definition}[Control-flow guard synthesis]
\label{def:cf-pbe}
For a data-dependent cut $(\oplus, \Sigma_1, \ldots, \Sigma_n)$ with sublogs $L_1, \ldots, L_n$ and a branch $i$, let the positive and negative examples be
\[
P_i = [\,\hat{\sigma} \mid \sigma \in L_i\,],
\qquad
N_i = \biguplus_{j \neq i}[\,\hat{\sigma} \mid \sigma \in L_j\,],
\]
where $\hat{\sigma} = \textit{prev}(\textit{first}(\sigma))$. Both are multisets, with $\biguplus$ for multiset union: each trace contributes one example, so a read state shared by several traces occurs once per trace.

The task is then to synthesize a Boolean expression $g^i$ such that $g^i(p)$ for all $p \in P_i$ and $\neg\, g^i(n)$ for all $n \in N_i$.
\end{definition}

\begin{definition}[Execution guard synthesis]
\label{def:exec-pbe}
For a leaf activity $a$ with events $E_a$ and written attributes $W(a)$, synthesize for each $v \in W(a)$ a function $f_v$ with $f_v(\textit{prev}(e)) = \#_v(e)$ for every $e \in E_a$ that writes $v$, and assemble $g_a$ from the results, as an obligation where every occurrence of $a$ writes $v$ and as an optional clause otherwise.
\end{definition}

A guard that classifies every example correctly does not necessarily exist, so DAIM ranks candidates by their \emph{accuracy}, the fraction of examples they classify correctly.

On the running example, the redo-loop's termination predicate is one such PBE instance: the positive examples are the read states at the points that terminate (ship), $\{(\attr{bal}{=}100,\attr{tot}{=}64),$ $(\attr{bal}{=}90,\attr{tot}{=}70),$ $(\attr{bal}{=}50,\attr{tot}{=}24), \ldots\}$, and the negatives are those that restart, $\{(\attr{bal}{=}50,\attr{tot}{=}64), \ldots\}$; synthesis returns \cfg{\attr{bal} \ge \attr{tot}}.

\paragraph{Pre-synthesis shortcuts.}
Before DAIM invokes any synthesis strategy, four cases short-circuit the synthesis of a branch guard, checked in this order:
\begin{itemize}
    \item if $P_i = \emptyset$, return \cfg{\textit{false}}: the branch is never taken in the observed data;
    \item if $N_i = \emptyset$, return \cfg{\textit{true}}: there is nothing to separate the branch from;
    \item if, for some attribute $v$, the guard \cfg{v = \bot} or \cfg{v \neq \bot} perfectly separates $P_i$ from $N_i$, return it directly: whether an attribute has been written yet is often the entire decision;
    \item if the examples in $P_i \cup N_i$ contain no data attributes at all, there is nothing to build a guard from; return the permissive \cfg{\textit{true}}.
\end{itemize}
A branch resolved by a shortcut never invokes the synthesis strategies and is never subject to the quality gates, both described below.

\subsubsection{Synthesis Strategies}
We solve the cf-guard problem (Definition~\ref{def:cf-pbe}) with two complementary strategies, SyGuS and decision trees, which trade off completeness, expressiveness, and computational cost, and we combine them in a portfolio. The e-guard problem (Definition~\ref{def:exec-pbe}) asks for a value-producing term rather than a Boolean separator, so the decision-tree strategy does not apply to it; we solve it with SyGuS alone.

\emph{SyGuS.} We encode Definition~\ref{def:cf-pbe} as a syntax-guided synthesis problem~\citep{sygus-2013} and solve it with an SMT solver~\citep{cvc5-2022,cegqi-smt-2015}. The guard grammar is built for each individual instance from the types and constants appearing in the examples, and its expressions use linear arithmetic, relational comparisons over integer and real variables, string equalities, and Boolean operators (detailed in Appendix~\ref{app:synthesis}). This strategy is complete for its grammar: if no guard in the grammar separates the examples, the solver reports infeasibility. Encoding the problem over SMT theories also makes the approach extensible, since the guard language may draw on any supported background theory. The downside is cost, since a single solver call may take minutes for one branch on a large log, which the refinement loop mitigates.

\emph{Decision trees.} We encode each example as a feature vector (numeric attributes pass through, Booleans map to $\{0,1\}$, and strings are one-hot encoded) and train a binary decision-tree classifier with scikit-learn~\citep{scikit-learn-2011}. Then we extract the guard as a Python expression from the tree paths leading to a positive classification leaf. Its runtime is bounded, at most a few seconds per run, and it always returns a guard, but the guard is only guaranteed to separate the examples when they are separable in its feature space. Since every tree node compares one attribute to a constant, the strategy cannot express a relation between two attributes, such as the running example's \cfg{\attr{bal} \ge \attr{tot}}, which SyGuS synthesizes~directly.



\paragraph{Counterexample-guided refinement.}
The cost of SyGuS grows with the number of examples, so instead of providing the full set at once, we use a counterexample-driven loop inspired by CEGIS~\citep{sketching-2006}. We synthesize from a small batch, evaluate the candidate on all examples, add a bounded number of misclassified examples, and repeat until the candidate reaches 1.0 accuracy or a limit is reached (Appendix~\ref{app:synthesis}). A round that returns nothing, whether the backend proves infeasibility or runs out of time, ends refinement but keeps the candidates earlier rounds produced. Two budgets bound the loop: $420$\,s for one branch or written attribute, and $300$\,s for any single backend call within it, both identical for every strategy. Because the grammar is built from the full example set even when a round constrains only a batch, a round in which SyGuS reports infeasibility proves that no guard in the grammar separates all examples. A round that returns a guard is exact only on its batch, so the loop scores it on every example.

\paragraph{Portfolio.}
By default the strategies run as a \emph{portfolio}: all of them concurrently on the same PBE instance, under a shared cancellation flag. The first guard with accuracy $1.0$ cancels the run and gets selected; if no strategy finds one within the budgets, the portfolio selects the highest-accuracy candidate across all of them at the end, with ties broken toward fewer AST nodes and then shorter expressions. This yields a perfectly accurate guard whenever any single strategy would find one. A perfect separator often does not exist, because the log may not determine the choice: the deciding attribute may not have been recorded, or a human may have overridden it. Admitting the best candidate therefore relaxes the exact separation required by the cut definitions to a best-effort criterion. DAIM commits the selected candidate only if it clears two gates: an \emph{accuracy} of at least $0.8$ on the branch's examples, and a \emph{size} of at most $40$ AST nodes, which keeps guards readable and curbs overfitted case distinctions. If some branch of a data-dependent cut yields no candidate clearing both gates, the miner rejects the entire cut and proceeds as if it had never found the cut, continuing with other cuts or the fall-through.

\paragraph{Execution guards.}
Unlike cf-guards, e-guards need only reproduce a written value from the read state (Definition~\ref{def:exec-pbe}), so each write clause is resolved in three tiers over the events that write the attribute in question. If every one of them writes the same value, the clause is that \emph{constant} and no solver runs, e.g.\ \eg{\attr{status}^w = \text{``shipped''}} on \act{Ship}. Otherwise we synthesize a \emph{functional} clause with SyGuS, over a grammar whose start symbol has the sort of the written attribute instead of $\mathbb{B}$. Numeric writes are synthesized in the reals, with integer reads lifted by $\textsl{to\_real}$. Multiplication is available only with a constant coefficient, so terms stay affine in the reads, and division only as a one-level ratio between observed nonzero constants. With this ratio, the grammar can express rational coefficients on integer data. For example, CVC5 recovers the running example's \eg{\attr{tot}^w = 0.8\,\attr{tot}^r} by writing $0.8$ as the ratio of an observed written value, $160$, to an observed read value, $200$ (Appendix~\ref{app:synthesis}). If no term reproduces every one of those events, the clause degrades to \emph{unconstrained}, \eg{v^w = {?}}.

\section{Evaluation}
\label{sec:eval}

\begin{table*}[t]
\centering
{\small
\setlength{\tabcolsep}{4pt}
\begin{tabular}{l >{\columncolor{gray!15}}r >{\columncolor{gray!15}}r rr rr rr rr}
\toprule
& \multicolumn{2}{>{\columncolor{gray!15}}c}{Fitness} & \multicolumn{2}{c}{Fitness (no guards)} & \multicolumn{2}{c}{Places} & \multicolumn{2}{c}{Trans.} & \multicolumn{2}{c}{Guards} \\
\cmidrule(lr){2-3}\cmidrule(lr){4-5}\cmidrule(lr){6-7}\cmidrule(lr){8-9}\cmidrule(lr){10-11}
Dataset & DAIM & CoCoMoT & DAIM & CoCoMoT & DAIM & CoCoMoT & DAIM & CoCoMoT & DAIM & CoCoMoT \\
\midrule
Hospital Billing & 0.93 & 0.89 & 0.95 & 0.94 & 13 & 34 & 28 & 36 & 8 & 16 \\
Sepsis & 0.71 & 0.55 & 0.74 & 0.55 & 29 & 48 & 38 & 36 & 6 & 2 \\
Road Traffic Fine & 0.98 & 0.98 & 0.98 & 0.98 & 13 & 9 & 18 & 19 & 2 & 11 \\
\bottomrule
\end{tabular}
}
\caption{Trace fitness of the best Data-Aware Inductive Miner (DAIM) configuration versus the CoCoMoT baseline, with guards (highlighted) and without, alongside each net's size (places, transitions, guards). Where several configurations tie at two decimals, we report the one whose guards prune the most branching (Table~\ref{tab:guard-ambiguity}).}
\label{tab:daim-vs-cocomot}
\end{table*}

We evaluate our instantiation of DAIM on real-world datasets commonly used in the business process community, addressing three research questions:

\textbf{Q1:}
How do processes mined by DAIM compare against processes manually built by experts, and against a known ground truth?

\textbf{Q2:}
Does coupling guard synthesis into discovery produce better data-aware models than fitting guards onto a fixed structure afterwards?

\textbf{Q3:}
How do the different strategies for guard synthesis compare against each other, and what guards does synthesis produce in practice?

\subsubsection{Implementation and datasets}
We implement DAIM in Rust v1.97, solving SyGuS queries with CVC5 1.3.4~\citep{cvc5-2022} and learning decision trees with Python 3.14 and sklearn 1.8~\citep{scikit-learn-2011}; the implementation, the synthetic log generators, and the evaluation scripts are available at \url{https://github.com/Marghrid/daim}. All experiments ran on a MacBook Pro with an Apple M4 Pro (14 cores) and $48$\,GB of RAM under macOS~26.5; each reported net is the product of a single discovery run. Log sampling is seeded and decision-tree synthesis is deterministic. SyGuS and portfolio runs are bounded by wall-clock time and may not reproduce identically in every run, since a solver call that times out in a run may succeed in another, leading to different cuts being accepted. The evaluation uses three real-world event logs widely used in the process-mining community, Hospital Billing~\cite{hospital-billing-log}, Sepsis~\cite{sepsis-log}, and Road Traffic Fine~\cite{road-traffic-fine-log}. They span more than two orders of magnitude in trace count (roughly $1$k to $150$k traces), record $11$--$18$ activities, and carry $11$--$27$ event-level attributes over Boolean, numeric, and categorical types (Appendix~\ref{app:datasets}). Alongside the real logs, we generate a synthetic log from a known process, which serves as ground truth: the webshop log of Example~\ref{ex:running} (Appendix~\ref{app:webshop}).

\subsubsection{Mining on samples, scoring on full logs}
Guard synthesis does not scale to hundreds of thousands of traces. Each data-dependent cut issues one synthesis query per branch, with one example per trace that reaches the decision point, and a larger log brings both more examples and more constants into the grammar built from them (\S\ref{sec:synthesis}). We therefore mine each model from a sample of $128$ or $256$ traces and score it on the full, unsampled log, reporting the highest-fitness net; Appendix~\ref{app:sampling} gives the full matrix. Samples are of two kinds. A random sample draws traces with a fixed seed. A \emph{variant} sample groups the log's traces by activity sequence and data valuation and takes one trace from each of the largest groups, so it covers far more of the log than a random sample of the same size ($256$ variants cover $90\%$ of Hospital Billing and $89\%$ of Road Traffic Fine), but discards how often each behavior occurs. Neither kind is better on every log. On Sepsis, variant samples bring little, because its variants almost never repeat ($846$ variants among $1{,}050$ traces). The nets reported below come from a random $128$-trace sample on Hospital Billing and Sepsis, and from the $256$ largest variants on Road Traffic Fine.

\paragraph{Configurations.}
We mine each dataset under every combination of cf-guard synthesis strategy (decision trees, SyGuS, and the portfolio of the two) and mode (coupled and decoupled, introduced in Q2). All runs use the infrequency-filtering IMf variant~\citep{inductive-miner-infrequent-2013}, with the parameters of Table~\ref{tab:synth-config} (Appendix~\ref{app:synthesis}).

\paragraph{Language-model strategies.}
DAIM also implements a third cf-guard strategy, which uses an LLM as the synthesizer. The model receives the positive and negative examples as Python assertions and returns a Python predicate, which DAIM checks against the examples and translates into its own guard language. Failing assertions go back to the model, up to four queries per synthesis call, inside the same refinement loop and under the same budgets as SyGuS. We instantiated it with three freely available models: Llama~3.3 70B~\citep{llama-3-2024} and Gemini~2.5 Flash~\citep{gemini-2-5-2025} through the free tiers of Groq and Google, and Gemma~4~\citep{gemma-4-2026} run locally through Ollama. All three return a correct guard on a simple, two-variable test problem, but none produced usable guards on our logs. Both hosted models were rate-limited within a few requests, and Llama's guards were wrong; Gemma solved only the simplest problems, and was too slow to help where both SyGuS and the decision tree failed.

\subsubsection{Q1: How do processes mined by DAIM compare against expert-built nets and ground truth?}

The baseline for Q1 is the set of expert-built DPNs distributed with the CoCoMoT conformance checker~\cite{cocomot-bpm,cocomot-journal,cocomot-uncert,cocomot-uncert-journal} for the same three logs. We report \emph{trace fitness}, the fraction of the log's traces that the net replays: a trace replays if the net can fire one transition per event, in order, with silent transitions in between, such that every guard holds on the data at that point. Guard-free fitness ignores the guards. We compute both with the same replay for the DAIM nets and the CoCoMoT nets. Table~\ref{tab:daim-vs-cocomot} compares DAIM against them by trace fitness; the guard-free columns replay the same nets with their guards ignored, and show how much of each net's fitness is due to its control flow alone. For DAIM, this control flow can differ from what the Inductive Miner discovers without data, because DAIM has already rejected the cuts for which no guard cleared the quality gates. Appendix~\ref{app:guards} shows representative discovered guards.

DAIM reaches higher guarded fitness than CoCoMoT on Hospital Billing and Sepsis, and matches it on Road Traffic Fine. The Sepsis gain ($0.71$ vs.\ $0.55$) is mostly control flow, its guard-free fitness already being $0.74$ vs.\ $0.55$. Guards can only lower fitness, since they block transitions the control flow alone would allow. On Hospital Billing, the DAIM net and the expert net start from similar guard-free fitness ($0.95$ and $0.94$), but DAIM's guards block fewer traces, so its fitness drops only to $0.93$, against the expert net's $0.89$. On Road Traffic Fine, DAIM's two guards block no trace.

What guards provide is a reduction in ambiguity. We measure ambiguity as the \emph{mean branching factor}, the average number of activities the model allows per replayed state~\citep{multi-perspective-precision-2015}. On the best net per dataset, the guards lower it by $22.2\%$, $19.8\%$, and $17.1\%$ (Appendix~\ref{app:eval-tables}), at almost no cost in fitness. On the webshop, they lower it to exactly $1$, so at every replayed state the model allows a single next activity and is fully deterministic (Appendix~\ref{app:webshop}). The branching factor counts two kinds of allowed activities. At a choice, several activities are allowed but only one should happen, and this is the ambiguity guards remove. In a parallel block, all activities of its branches are allowed at once, because all of them must happen in some order; they raise the count, but there is no decision to make and no guard should restrict them. The raw values therefore include each net's parallelism, which is the same with and without guards, and only the reduction measures the choices the guards resolve.

\subsubsection{Q2: Does coupling guard synthesis into discovery pay off?}

\begin{table}[t]
\centering
{\small
\setlength{\tabcolsep}{4pt}
\begin{tabular}{l r r r r r r}
\toprule
& \multicolumn{2}{c}{Fitness} & \multicolumn{2}{c}{Precision} & \multicolumn{2}{c}{Ambiguity red.} \\
\cmidrule(lr){2-3}\cmidrule(lr){4-5}\cmidrule(lr){6-7}
Dataset & coup. & dec. & coup. & dec. & coup. & dec. \\
\midrule
Hospital & 0.93 & 0.93 & 0.19 & \textbf{0.34} & 22.2\% & \textbf{59.2\%} \\
Sepsis & \textbf{0.71} & 0.63 & 0.25 & \textbf{0.32} & 19.8\% & \textbf{37.6\%} \\
Road Fines & 0.98 & 0.98 & \textbf{0.73} & 0.60 & \textbf{17.1\%} & 10.1\% \\
\bottomrule
\end{tabular}
}
\caption{Coupled versus decoupled discovery, each dataset at the configuration reported in Table~\ref{tab:daim-vs-cocomot} so that only the mode varies. That configuration is the best-scoring one for coupled discovery, so decoupled is evaluated on a setting chosen for its competitor. Bold marks the larger value where the two differ at two decimals.}
\label{tab:coupled-vs-decoupled}
\end{table}

The premise of DAIM is that data should be able to veto a cut. To test it, our implementation also offers a \emph{decoupled} mode, which fixes the control flow first and fits guards onto it afterwards by replaying the log, as staged decision mining does. The two modes share all of the synthesis machinery of \S\ref{sec:synthesis} and differ only in whether synthesis can influence structure. In decoupled mode the structure is already fixed when guards are fitted, so the miner cannot reject any cut: a branch whose best candidate fails the quality gates keeps a permissive \cfg{\textit{true}} placeholder, and a branch the log never takes gets \cfg{\textit{false}}.

Table~\ref{tab:coupled-vs-decoupled} compares the two modes. On fitness they perform similarly: they tie on Hospital Billing and Road Traffic Fine, and coupled leads on Sepsis ($0.71$ vs.\ $0.63$). On data-aware precision~\citep{multi-perspective-precision-2015} and ambiguity reduction they differ, and neither mode is better on all logs. Decoupled is more precise on Hospital Billing and Sepsis, reaching precision $0.34$ against $0.19$ and removing $59.2\%$ of the branching ambiguity against $22.2\%$ on the former; coupled is more precise on Road Traffic Fine ($0.73$ vs.\ $0.60$, and $17.1\%$ vs.\ $10.1\%$). On Hospital Billing and Sepsis the gap is not structural: refitting the coupled net's guards the decoupled way, on its own structure, reproduces the decoupled precision ($0.35$ and $0.29$). It lies in the flower models and the base cases for an optional or repeated activity, which the miner cannot reject. In the runs reported here, DAIM kept the guards of such a construction only when every one of its branches had one, whereas decoupled keeps each branch's guard on its own. The extra guards make decoupled more precise, and on Sepsis they also cost it fitness ($0.63$ against $0.71$). On Road Traffic Fine the gap is structural, as described next. On the real logs, the two modes are thus close on fitness, except on Sepsis, where coupled leads, and each is more precise on different logs.

\paragraph{How the data changes the structure.}
On Road Traffic Fine, the data changes which structure the miner discovers. After a fine is created and sent, the offender may pay it, in one or more payments, and the process may add a penalty, which it does only for fines whose offender was notified. Both modes discover this penalty decision, a choice between \act{Add penalty} and a silent branch, and guard \act{Add penalty} with \cfg{\attr{notificationType} \neq \bot}, which holds once a notification has been recorded. They disagree one level up, on the block that contains the payments and the penalty decision. Some cases in the log neither pay nor receive a penalty, so the DFG supports an exclusive choice between the payment-and-penalty block and a silent branch that skips it. The coupled miner rejects this choice, because guard synthesis finds no guard of at most 40 nodes that separates the cases that skip the block from those that enter it; the decision tree learned for it has 178 nodes (\S\ref{sec:synthesis}). The miner instead places the block directly in the sequence, so every case reaches the penalty decision. Cases that neither pay nor receive a penalty still fit, because payments may be absent and the penalty is skipped whenever no notification is recorded. Decoupled discovery cannot reject the choice, so it keeps it, and since no guard of at most 40 nodes separates its branches, both get the placeholder \cfg{\textit{true}}. In the decoupled model, a notified case can therefore skip the penalty by taking the silent branch, so the guard on \act{Add penalty} no longer decides whether a penalty is added. At equal fitness, the coupled model is the more precise of the two (Table~\ref{tab:coupled-vs-decoupled}). The process that generated the log is unknown, so this result shows that the rejection lets the data govern the penalty decision for every case, not that the coupled structure is the true one.

\subsubsection{Q3: How do the synthesis strategies compare, and what guards do they produce?}

\begin{table}[t]
\centering
{\small
\begin{tabular}{lrrrrrr}
\toprule
& \multicolumn{3}{c}{Runtime (s)} & \multicolumn{1}{c}{\raisebox{-0.2\normalbaselineskip}[0pt][0pt]{Mean}} & \multicolumn{1}{c}{\raisebox{-0.2\normalbaselineskip}[0pt][0pt]{Max}} & \multicolumn{1}{c}{\raisebox{-0.2\normalbaselineskip}[0pt][0pt]{Port.}} \\
\cmidrule(lr){2-4}
\raisebox{0.3\normalbaselineskip}[0pt][0pt]{Strategy} & \multicolumn{1}{c}{Mean} & \multicolumn{1}{c}{Med.} & \multicolumn{1}{c}{Max} & \multicolumn{1}{c}{\raisebox{0.3\normalbaselineskip}[0pt][0pt]{acc.}} & \multicolumn{1}{c}{\raisebox{0.3\normalbaselineskip}[0pt][0pt]{size}} & \multicolumn{1}{c}{\raisebox{0.3\normalbaselineskip}[0pt][0pt]{wins}} \\
\midrule
sklearn & 1.00 & 0.88 & 5.44 & 0.998 & 40 & 66 \\
sygus & 16.73 & 0.22 & 288.51 & 0.972 & 14 & 47 \\
\bottomrule
\end{tabular}
}
\caption{Guard-synthesis strategies over all 113 portfolio runs, sharing identical time budgets. Max size is the largest guard AST node count for the strategy; portfolio wins is how often the strategy's candidate was selected.}
\label{tab:synthesis-strategy-comparison}
\end{table}

Table~\ref{tab:synthesis-strategy-comparison} aggregates, for each strategy, the guard, accuracy, and synthesis time recorded at every data-dependent cut. The two strategies are about equally accurate but differ in synthesis time. SyGuS is near-instant when a simple separator exists (median $0.22$\,s) but has a heavy tail (max $289$\,s), whereas the decision tree always returns within a bounded time (median $0.88$\,s, max $5.4$\,s). Table~\ref{tab:cvc5-vs-sklearn-regimes} (Appendix~\ref{app:eval-tables}) compares their synthesis times on the $24$ problems where both found a guard of accuracy $1.0$, grouped by which found it first. On the $16$ where CVC5 is faster, it is up to nine times faster; on the other $8$, it is up to $84$ times slower. Their mean accuracies are $0.998$ for the decision tree and $0.972$ for SyGuS. The gap comes from refinement: when it stops at the round or time limit, the miner commits the best inexact SyGuS candidate that clears the accuracy gate (\S\ref{sec:synthesis}). The decision tree fits the whole example set at once and has no such gap.

Trace fitness can favor a weaker synthesizer, because every cut it fails to guard is replaced by a more permissive fall-through. The miner admits a cut only when its branches can be guarded, so a weaker synthesizer rejects more cuts, ultimately leaving a flower model that accepts almost any behavior. On Hospital Billing at a $128$-trace sample, the decision-tree synthesizer reaches trace fitness $0.93$ and the portfolio $0.91$, although on every problem the portfolio returns the best candidate that any of its strategies finds. The portfolio's net removes $46.9$\% of the branching ambiguity against the tree's $22.2$\%, because it finds guards for $7$ of the $10$ data-dependent cuts and keeps them, where the tree keeps $4$. We therefore report fitness alongside precision and ambiguity reduction.

A cut survives only if some strategy guards every branch, so on any single cut the portfolio is at least as likely to keep it as either component. Over a whole run this need not hold. Whether a cut is guarded decides the structure below it, so the runs of the three strategies do not attempt the same cuts, and only whole-run measures can compare them. On the webshop (Appendix~\ref{app:webshop}), the choice of strategy changes the structure of the whole model. The loop guard \cfg{\attr{tot} > \attr{bal}} relates two variables, which a decision tree cannot express (\S\ref{sec:synthesis}), so no decision-tree candidate clears the quality gates. With the decision tree, the miner rejects the loop cut, and the body of the process collapses into a flower model that admits its six inner activities in any order. Every branch of this flower carries \cfg{\textit{true}}, so the mean branching factor stays at $6.38$, as without guards. SyGuS recovers the loop guard, and with it the correct structure. The flower model still has trace fitness $1.00$, since it accepts everything, including behavior the real process~forbids.

Across the $42$ coupled runs, e-guard synthesis produces $1{,}053$ write clauses: $582$ resolve to a constant, $468$ are left unconstrained, and only $3$ are functions of the read state, all on the synthetic webshop. On the real logs, no write is reproduced as a function of the values read. The webshop shows that the grammar can express such functions (Appendix~\ref{app:webshop}).

\section{Conclusions and Future Work}

Process discovery commonly treats control flow and data as separate concerns, discovering the process structure first and explaining its decisions afterwards. We showed that they can instead be discovered jointly, and that doing so changes what a discovered model is able to say. Data-aware process trees represent control flow together with the data conditions that govern it, and the Data-Aware Inductive Miner discovers the two jointly through a change of principle: a data-dependent cut is admitted only when a predicate synthesized from the log reproduces the branch it induces, letting the data veto a cut that control flow alone would accept. Because the modification changes only the conditions under which cuts are accepted, it composes with the Inductive Miner variants that differ in how the DFG is built. It also preserves the block structure of the standard construction, and well-formed guards add neither data deadlocks nor ambiguous choices to that structure.

Guard synthesis is formulated as programming by example and solved with a portfolio of SyGuS and decision-tree methods, and the accuracy of every guard it produces is known. Across three real-world logs, DAIM produced accurate, compact models: it matched or exceeded expert-built DPN fitness on all three, synthesized every guard automatically, and reduced decision ambiguity by $20\%$ on average using only a few compact guards. On the synthetic webshop, whose generating process is known, it recovered the process tree and its control-flow guards. Against the same miner run in decoupled fashion, coupling proved neither uniformly better nor worse on conformance. The two modes are close on fitness except on Sepsis, where coupling leads, and each is more precise on different logs. A cut survives only when the data can justify it, so a choice or loop enters the coupled model only when a guard explains it. On Road Traffic Fine, this changes the discovered structure: the coupled miner rejects a choice that would let cases skip the penalty decision, so the guard on adding a penalty applies to every case (Q2).


\paragraph{Limitations.} Guard synthesis runs on sampled logs, so a guard can generalize poorly to the full log. Write conformance is checked exactly, and admitting a relative tolerance for real-valued writes remains open. The cut conditions assume exact separation, which the implementation deliberately relaxes behind its quality gates, and the soundness result is conditional on well-formedness of the discovered guards, a property of the model that the implementation does not yet enforce. Optional write clauses have no faithful counterpart in the DPN target and export as unconstrained. And the guard veto applies only to data-dependent cuts, so behavior that consolidates into a valid sequence or parallel cut is invisible to it.

These limits chart the future work: scaling synthesis to larger logs, shrinking the constant pool of the e-guard grammar so that synthesis still finds functional e-guards on larger samples, extending the portfolio with further strategies, and enforcing guard completeness and mutual exclusivity at discovery time. Coupling control flow and data at discovery time thus yields models that capture not only what a process does but why.

\section*{Acknowledgments}

This work was partly supported by Portuguese national funds through Fundação para a Ciência e a Tecnologia, I.P. (FCT) under projects UID/50021/2025 (DOI: https://doi.org/10.54499/UID/50021/2025),  UID/PRR/50021/2025 (DOI: https://doi.org/10.54499/UID/PRR/50021/2025), and the Carnegie Mellon Portugal PhD
fellowship SFRH/BD/151467/2021.

\bibliography{bibs}

\clearpage

\appendix
\setcounter{secnumdepth}{2}
\section{Appendix: The Redo-Loop Cut}
\label{app:redo-loop}

This appendix gives the full definition of the redo-loop cut and its log split, summarized in the main text. We write $R = \{2, \ldots, n\}$ for the indices of the redo partitions and, as in the main text, $\hat{\sigma} = \textit{prev}(\textit{first}(\sigma))$ for the read state at the first event of a trace $\sigma$.

\begin{definition}[Redo-loop cut]
A cut $(\circlearrowleft, \Sigma_1, \ldots, \Sigma_n)$, where $\Sigma_1$ is the ``do'' partition and $\Sigma_i$ for $i \in R$ are the ``redo'' partitions, inducing sublogs $L_1, \{L_i\}_{i \in R}$ and the termination sublog $L_\omega$, is a \emph{redo-loop cut} if
\begin{enumerate}
    \item $n \geq 2$;
    \item all start and end activities lie in the do body, that is, $\Sigma_L^{\textit{start}}\cup\Sigma_L^{\textit{end}}\subseteq\Sigma_1$;
    \item every do activity that is directly followed by a redo activity is an end activity,
    \[
    \{a \in \Sigma_1 \mid \exists i \in R,\, \exists b \in \Sigma_i:\, a \mapsto_L b\} \subseteq \Sigma_L^{\textit{end}};
    \]
    \item every do activity that directly follows a redo activity is a start activity,
    \[
    \{a \in \Sigma_1 \mid \exists i \in R,\, \exists b \in \Sigma_i:\, b \mapsto_L a\} \subseteq \Sigma_L^{\textit{start}};
    \]
    \item distinct redo branches are mutually exclusive,
    \[
    \forall i, j \in R,\, \forall a \in \Sigma_i,\, \forall b \in \Sigma_j:\ i \neq j \implies a \not\mapsto_L b;
    \]
    \item a redo activity reachable from some end activity is reachable from all of them,
    \begin{align*}
    \forall i \in R,\, \forall b \in \Sigma_i:\ &\bigl(\exists a \in \Sigma_L^{\textit{end}}:\, a \mapsto_L b\bigr) \\
    &\implies \bigl(\forall a' \in \Sigma_L^{\textit{end}}:\, a' \mapsto_L b\bigr);
    \end{align*}
    \item a redo activity leading into some start activity leads into all of them,
    \begin{align*}
    \forall i \in R,\, \forall b \in \Sigma_i:\ &\bigl(\exists a \in \Sigma_L^{\textit{start}}:\, b \mapsto_L a\bigr) \\
    &\implies \bigl(\forall a' \in \Sigma_L^{\textit{start}}:\, b \mapsto_L a'\bigr);
    \end{align*}
    \item each redo branch is selected by a data predicate,
    \begin{align*}
    \forall i \in R\ \exists\, p_i \ \text{s.t.}\
    & \forall \sigma \in L_i:\, p_i(\hat{\sigma}), \ \text{and} \\
    & \forall j \in \{\omega\} \cup (R \setminus \{i\}), \\
    & \quad\ \forall \rho \in L_j:\, \neg\, p_i(\hat{\rho});
    \end{align*}
    \item termination is governed by a data predicate,
    \begin{align*}
    \exists\, p_\omega \ \text{s.t.}\ &\bigl(\forall \sigma \in L_\omega:\, p_\omega(\hat{\sigma})\bigr) \\
    &\wedge \bigl(\forall j \in R,\, \forall \rho \in L_j:\, \neg\, p_\omega(\hat{\rho})\bigr).
    \end{align*}
\end{enumerate}
\end{definition}

Conditions 1--7 are the structural conditions of the original miner~\citep{inductive-miner-2013}, unchanged from its non-data-aware loop cut. They ensure that execution exits and re-enters the loop only at the body's boundaries, that the redo branches are separable in the control flow, and that every iteration can follow every other. Conditions 8--9 are DAIM's data requirements, mirroring the exclusive choice at each of the loop's decision points. Condition 8 requires a \emph{redo-selection predicate} $p_i$ for each redo branch, separating the iterations that took that branch from those that took any other branch or terminated. Condition 9 requires a \emph{termination predicate} $p_\omega$, separating the read states at which execution left the loop from those at which it repeated. The predicates apply to $\hat{\sigma}$, the read state after a pass through the do body, which is where the decision is made; for a $\langle \omega \rangle$ trace that state is the case's final read state, so the termination predicate gets one positive example per case.

\begin{definition}[Log split for redo-loop cuts]
Given a redo-loop cut $(\circlearrowleft, \Sigma_1, \ldots, \Sigma_n)$, the sublogs are built as follows. First, each trace $\sigma \in L$ is extended with a final termination event carrying a distinguished activity marker $\omega \notin \Sigma_L$ and writing no data attributes ($W(\omega) = \emptyset$). Each extended trace is then \emph{unfolded} into iteration traces $\sigma^{(1)}, \ldots, \sigma^{(k)}$ whose concatenation is $\sigma$, where each $\sigma^{(j)}$ consists of a pass through the do body $\Sigma_1$ followed either by the events of a single redo partition $\Sigma_i$ ($i \in R$) or by the termination event $\omega$. The sublogs are
\begin{align*}
L_1 &= \{\langle e \in \sigma^{(j)} \mid \#_{\textit{act}}(e) \in \Sigma_1 \rangle \mid \\
    &\qquad\quad\, \sigma \in L,\ j \in \{1, \ldots, k\}\}, \\
L_i &= \{\langle e \in \sigma^{(j)} \mid \#_{\textit{act}}(e) \in \Sigma_i \rangle \mid \sigma \in L, \\
    &\qquad\quad\, j \in \{1, \ldots, k\}, \\
    &\qquad\quad\, \exists e' \in \sigma^{(j)}:\ \#_{\textit{act}}(e') \in \Sigma_i\}, \\
    &\qquad\quad\, \text{for } i \in R, \\
L_\omega &= \{\langle e \in \sigma^{(j)} \mid \#_{\textit{act}}(e) = \omega \rangle \mid \sigma \in L, \\
    &\qquad\quad\, j \in \{1, \ldots, k\}, \\
    &\qquad\quad\, \exists e' \in \sigma^{(j)}:\ \#_{\textit{act}}(e') = \omega\}.
\end{align*}
Thus the do sublog $L_1$ contains one projected trace per iteration of every original trace, each redo sublog $L_i$ contains a projected trace only for the iterations that executed $\Sigma_i$, and the termination sublog $L_\omega$ contains one $\langle \omega \rangle$ per original trace, whose read state $\hat{\sigma} = \textit{prev}(\omega)$ is that trace's final read~state.
\end{definition}

\section{From Data-Aware Process Trees to Data Petri Nets}
\label{app:dpn}

This appendix recalls the Data Petri Net formalism and details the block-structured translation summarized in the main~text.

\subsection{Data Petri Nets}
We adopt the Petri-net-with-data formalism of \citet{data-aware-process-mining-2013}, in the line of Petri nets extended with data variables and guards~\citep{SidorovaST11,balanced-multiperspective-2016}. A DPN extends a Petri net with a set of typed process variables. Each transition models an activity: it reads and writes some of the variables, and it carries a guard, a Boolean expression over the values it reads and writes, that blocks it while false; an unguarded transition has guard \textsl{true}. A transition fires only when its guard evaluates to true and all of its input places are marked.

\subsection{Block-Structured Translation}
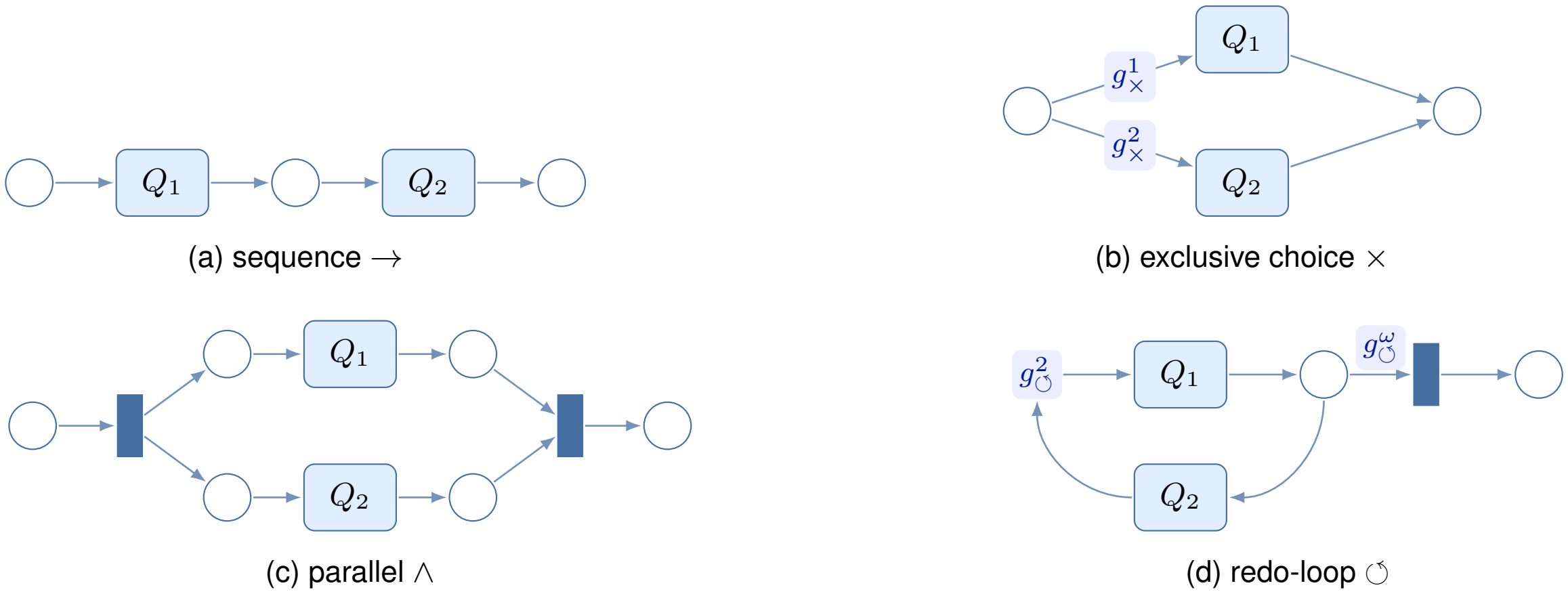
\begin{figure*}[t]
\centering
{\sffamily
\tikzset{
  pl/.style={circle, draw=steel, fill=white, minimum size=4.6mm, inner sep=0pt},
  si/.style={rectangle, draw=steel, fill=steel, minimum height=6mm, minimum width=2.4mm, inner sep=0pt},
  blk/.style={rounded corners=3pt, draw=steel, fill=aliceblue, minimum width=9mm, minimum height=6.5mm, font=\small},
  fl/.style={->, >={Latex[length=1.5mm]}, steel!75, line width=0.5pt, shorten >=0.5pt, shorten <=0.5pt},
}
\begin{minipage}[t]{0.46\textwidth}\centering
\begin{tikzpicture}
  \node[pl] (p0) at (0,0) {}; \node[blk] (q1) at (1.3,0) {$Q_1$};
  \node[pl] (p1) at (2.6,0) {}; \node[blk] (q2) at (3.9,0) {$Q_2$};
  \node[pl] (p2) at (5.2,0) {};
  \draw[fl] (p0)--(q1); \draw[fl] (q1)--(p1); \draw[fl] (p1)--(q2); \draw[fl] (q2)--(p2);
\end{tikzpicture}\\[2pt]{\small (a) sequence $\rightarrow$}
\end{minipage}\hfill
\begin{minipage}[t]{0.5\textwidth}\centering
\begin{tikzpicture}
  \node[pl] (pin) at (0,0) {};
  \node[blk] (q1) at (2.1,0.7) {$Q_1$}; \node[blk] (q2) at (2.1,-0.7) {$Q_2$};
  \node[pl] (pout) at (4.2,0) {};
  \draw[fl] (pin)--(q1) node[cfbox,pos=0.55]{$g^1_\times$}; \draw[fl] (q1)--(pout);
  \draw[fl] (pin)--(q2) node[cfbox,pos=0.55]{$g^2_\times$}; \draw[fl] (q2)--(pout);
\end{tikzpicture}\\[2pt]{\small (b) exclusive choice $\times$}
\end{minipage}
\\[1.3em]
\begin{minipage}[t]{0.52\textwidth}\centering
\begin{tikzpicture}
  \node[pl] (pin) at (0,0) {}; \node[si] (ts) at (0.95,0) {};
  \node[pl] (pa) at (1.9,0.7) {}; \node[blk] (q1) at (3.1,0.7) {$Q_1$}; \node[pl] (pa2) at (4.3,0.7) {};
  \node[pl] (pb) at (1.9,-0.7) {}; \node[blk] (q2) at (3.1,-0.7) {$Q_2$}; \node[pl] (pb2) at (4.3,-0.7) {};
  \node[si] (tj) at (5.25,0) {}; \node[pl] (pout) at (6.2,0) {};
  \draw[fl] (pin)--(ts); \draw[fl] (ts)--(pa); \draw[fl] (ts)--(pb);
  \draw[fl] (pa)--(q1); \draw[fl] (q1)--(pa2); \draw[fl] (pb)--(q2); \draw[fl] (q2)--(pb2);
  \draw[fl] (pa2)--(tj); \draw[fl] (pb2)--(tj); \draw[fl] (tj)--(pout);
\end{tikzpicture}\\[2pt]{\small (c) parallel $\wedge$}
\end{minipage}\hfill
\begin{minipage}[t]{0.44\textwidth}\centering
\begin{tikzpicture}
  \node[pl] (pin) at (0,0) {}; \node[blk] (q1) at (1.4,0) {$Q_1$};
  \node[pl] (pmid) at (2.8,0) {}; \node[si] (tx) at (3.8,0) {}; \node[pl] (pout) at (4.9,0) {};
  \node[blk] (q2) at (1.4,-1.2) {$Q_2$};
  \draw[fl] (pin)--(q1); \draw[fl] (q1)--(pmid);
  \draw[fl] (pmid)--(tx) node[cfbox,pos=0.5,above=1pt]{$g^\omega_{\circlearrowleft}$}; \draw[fl] (tx)--(pout);
  \draw[fl] (pmid) to[out=-90,in=0] (q2) node[cfbox,pos=0.4]{$g^2_\circlearrowleft$};
  \draw[fl] (q2) to[out=180,in=-90] (pin);
\end{tikzpicture}\\[2pt]{\small (d) redo-loop $\circlearrowleft$}
\end{minipage}
}
\caption{Block-structured Petri-net patterns for the four process-tree operators, following the standard Inductive Miner translation~\citep{inductive-miner-2013}. Subtrees $Q_i$ are blocks with a single input and output place; silent transitions (the parallel split and join, and the loop exit) are the filled bars. The exclusive-choice and redo branches carry their cf-guard ($g^i_\times$, $g^i_\circlearrowleft$) as a precondition on the branch's first transition, and the loop exit carries the termination guard $g^\omega_{\circlearrowleft}$; each leaf inside a block carries its activity's e-guard as a write~annotation.}
\label{fig:dpn-patterns}
\end{figure*}

The translation expands the control-flow skeleton of a DAPT exactly as in the data-unaware Inductive Miner~\citep{inductive-miner-2013}: each operator node becomes the standard block-structured Petri-net pattern of Figure~\ref{fig:dpn-patterns}, in which a subtree $Q_i$ is a block with a single input and a single output place. \emph{Sequence} (Fig.~\ref{fig:dpn-patterns}a) chains the blocks through shared places, and \emph{parallel} (Fig.~\ref{fig:dpn-patterns}c) brackets the branch blocks with a silent split and join. \emph{Exclusive choice} (Fig.~\ref{fig:dpn-patterns}b) places all branches between one shared input and one shared output place, and the \emph{redo-loop} (Fig.~\ref{fig:dpn-patterns}d) runs the do body $Q_1$ from the entry to an intermediate place, from which each redo branch returns to the entry while a silent transition exits to the output.

What DAIM adds to this standard construction is only the guards, in two places. At a branch, the translation attaches the cf-guard of an exclusive-choice or redo branch as a \emph{precondition} to that branch's first transition, and the termination guard $g^\omega_{\circlearrowleft}$ to the silent exit transition. At a leaf, an activity $a$ becomes a transition whose write set is $W(a)$ and whose e-guard $g_a$ becomes a \emph{postcondition} constraining those written values; a silent $\tau$ transition writes nothing and takes no e-guard. A transition's precondition and postcondition together form its guard. A functional write clause turns into the primed equality $v' = f_v(\textit{prev})$, the convention existing data-aware tooling expects, so nets carrying discovered write functions remain consumable by it.

\begin{figure*}[t]
\centering
{\sffamily
\tikzset{
  pl/.style={circle, draw=steel, fill=white, minimum size=4.6mm, inner sep=0pt},
  tr/.style={rectangle, rounded corners=1.5pt, draw=steel, fill=aliceblue, minimum height=6mm, inner sep=3pt, font=\small},
  si/.style={rectangle, draw=steel, fill=steel, minimum height=6mm, minimum width=2.4mm, inner sep=0pt},
  fl/.style={->, >={Latex[length=1.5mm]}, steel!75, line width=0.5pt, shorten >=0.5pt, shorten <=0.5pt},
}
\resizebox{\textwidth}{!}{%
\begin{tikzpicture}
  \node[pl] (p0)     at (0,0)       {};
  \node[tr] (login)  at (1.2,0)     {\act{Login}};
  \node[pl] (p1)     at (2.5,0)     {};
  \node[tr] (select) at (3.7,0)     {\act{Select}};
  \node[pl] (pa)     at (4.9,0)     {};
  \node[tr] (add)    at (6.1,0)     {\act{Add}};
  \node[pl] (pb)     at (7.3,0)     {};
  \node[tr] (disc)   at (8.8,0.9)   {\act{Discount}};
  \node[tr] (nodisc) at (8.8,-0.9)  {\act{NoDiscount}};
  \node[pl] (pc)     at (10.3,0)    {};
  \node[tr] (check)  at (11.5,0)    {\act{Check}};
  \node[pl] (pmid)   at (12.7,0)    {};
  \node[si] (tw)     at (13.7,0)    {};
  \node[pl] (p2)     at (14.7,0)    {};
  \node[tr] (ship)   at (16.0,0)    {\act{Ship}};
  \node[pl] (p3)     at (17.3,0)    {};
  \node[tr] (restart) at (7.5,-2.3) {\act{Restart}};

  \draw[fl] (p0)--(login);   \draw[fl] (login)--(p1);
  \draw[fl] (p1)--(select);  \draw[fl] (select)--(pa);
  \draw[fl] (pa)--(add);     \draw[fl] (add)--(pb);
  \draw[fl] (pb)--(disc);
  \draw[fl] (pb)--(nodisc);
  \draw[fl] (disc)--(pc);   \draw[fl] (nodisc)--(pc);
  \draw[fl] (pc)--(check);  \draw[fl] (check)--(pmid);
  \draw[fl] (pmid)--(tw);   \draw[fl] (tw)--(p2);
  \draw[fl] (p2)--(ship);   \draw[fl] (ship)--(p3);
  \draw[fl] (pmid) to[out=-90,in=0]   (restart);
  \draw[fl] (restart) to[out=180,in=-90] (p1);

  \node[cfbox, above=1pt of tw]      {$\attr{bal}\ge\attr{tot}$};
  \node[cfbox, below=1pt of restart] {$\attr{bal}<\attr{tot}$};
  \node[egbox, above=2pt of login]   {$\attr{vip}^{w}{=}?\;\wedge\;\attr{bal}^{w}{=}?$};
  \node[egbox, above=2pt of add]     {$\attr{tot}^{w}{=}?$};
  \node[above=2pt of disc]           {\cfg{\attr{vip}}$\,\land\,$\eg{\attr{tot}^{w}{=}0.8\,\attr{tot}^{r}}};
  \node[cfbox, below=1pt of nodisc]  {$\neg\,\attr{vip}$};
  \node[egbox, below=2pt of ship]    {$\attr{status}^{w}{=}\text{``shipped''}$};
\end{tikzpicture}}
}
\caption{The Data Petri Net obtained from the running example's DAPT (Figure~\ref{fig:running}b) by the block-structured translation. Places are circles (the leftmost initially marked, the rightmost final), activity transitions are boxes, and the single silent transition, the loop exit, is the filled bar. cf-guards (blue) sit as preconditions on the first transition of each exclusive-choice and redo branch and on the loop exit; e-guards (red) annotate the values each activity writes. As in the operator patterns of Figure~\ref{fig:dpn-patterns}(b,d), the choice puts \act{Discount} and \act{NoDiscount} between two shared places with no silent transitions, and the redo branch \act{Restart} returns to the loop entry.}
\label{fig:dpn-webshop}
\end{figure*}
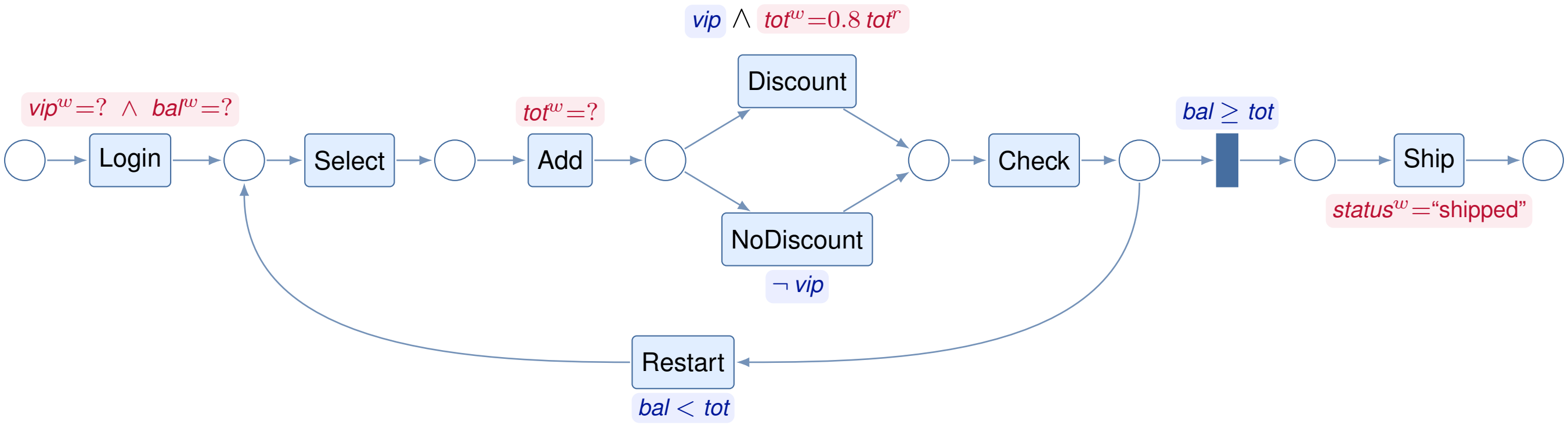

One DAPT construct has no faithful counterpart in the target: a DPN transition's write set is fixed across firings, so an optional clause cannot stay optional in the export. The export makes such a clause unconstrained. It treats \eg{v^w = {?}} the same way, declaring the variable written but leaving its value free. For the running example, the \act{Discount} and \act{NoDiscount} transitions carry \cfg{\attr{vip}} and \cfg{\neg\,\attr{vip}}, and the silent loop-exit transition carries \cfg{\attr{bal} \ge \attr{tot}}; Figure~\ref{fig:dpn-webshop} shows the full net.

\subsection{Soundness}
Block structure makes the resulting net sound independently of the data, and well-formedness ensures that the guards never block or duplicate a decision.

\begin{proposition}[Soundness]
\label{prop:soundness}
Let $M$ be the DPN obtained from a well-formed DAPT. Its control-flow skeleton is block-structured, hence a sound workflow net~\citep{inductive-miner-2013,workflow-nets-soundness-1997,workflow-nets-soundness-2011}; and because a well-formed DAPT has complete and mutually exclusive branch guards (\S\ref{sec:dapts}), exactly one branch is enabled at every reachable decision. The guards therefore introduce neither data deadlocks nor ambiguous~choices.
\end{proposition}

Soundness with data also requires that every case can complete. Well-formedness does not guarantee this, because whether a loop terminates depends on the values its activities write. A loop whose body always writes $x = 1$, with redo guard $x = 1$ and exit guard $x \neq 1$, is well-formed but never exits. Full soundness of $M$ therefore also requires that the exit guard of every loop eventually~holds.

\section{Guard Synthesis Details}
\label{app:synthesis}

This appendix expands the synthesis pipeline of \S\ref{sec:synthesis}: the SyGuS grammar, the decision-tree learner, the counterexample-guided refinement loop, and the portfolio that races them. Both cf-guards and e-guards are obtained by the same machinery over the programming-by-example instances of Definitions~\ref{def:cf-pbe} and~\ref{def:exec-pbe}. Solver and library versions, hardware, and the random seed are reported in the main-text Implementation paragraph and summarized in Table~\ref{tab:synth-config}.

\subsection{SyGuS grammar}
For each PBE instance we build the grammar below from the types and constants appearing in the examples $P_i \cup N_i$. The start symbol produces Boolean combinations of typed atoms; arithmetic is restricted to linear $+$ and $-$; and the literal constants are exactly the values observed in the examples, keeping the search space finite and specific to the instance.
{\small
\begin{align*}
\textit{Start} ::={}& \textit{true} \mid \textit{false} \mid \textit{BoolVar} \\
  &\mid \textit{IntExpr} \diamond \textit{IntExpr} \\
  &\mid \textit{RealExpr} < \textit{RealExpr} \mid \textit{RealExpr} > \textit{RealExpr} \\
  &\mid \textit{StringExpr} = \textit{StringExpr} \\
  &\mid \textit{Start} \wedge \textit{Start} \mid \textit{Start} \vee \textit{Start} \\
  &\mid \neg\, \textit{Start} \\
\textit{IntExpr} ::={}& \textit{IntVar} \mid \textit{IntConst} \\
  &\mid \textit{IntExpr} + \textit{IntExpr} \mid \textit{IntExpr} - \textit{IntExpr} \\
\textit{IntConst} ::={}& c_1 \mid \cdots \mid c_k \\
  &\mid \textit{IntConst} + \textit{IntConst} \mid \textit{IntConst} - \textit{IntConst} \\
\textit{RealExpr} ::={}& \textit{RealVar} \mid r_1 \mid \cdots \mid r_\ell \\
  &\mid \textit{RealExpr} + \textit{RealExpr} \mid \textit{RealExpr} - \textit{RealExpr} \\
\textit{StringExpr} ::={}& \textit{StringVar} \mid s_1 \mid \cdots \mid s_m
\end{align*}}

\noindent
where $\diamond \in \{>, <, =\}$; $c_1,\dots,c_k$ and $r_1,\dots,r_\ell$ are the integer and real constants appearing in the examples; and $s_1,\dots,s_m$ are the observed string values. Equality is available for integers and strings but deliberately excluded for reals: CVC5 satisfies a real equality with an exact rational constant, yielding degenerate separators such as $\attr{Leucocytes} = 28/5$ that do not survive re-evaluation against the observed data. CVC5~\citep{cvc5-2022} must return a guard satisfying every constraint it was given; otherwise the SyGuS strategy reports failure for that branch.

\subsection{Execution-guard grammar}
An e-guard's solution is a value-producing \emph{term} of the written attribute's sort, not a Boolean separator, so it uses a separate grammar. For a numeric attribute, integer- or real-valued alike, the term is synthesized in the reals:
{\small
\begin{align*}
\textit{Start} ::={}& \textit{RealVar} \mid \mathit{to\_real}(\textit{IntVar}) \mid C \\
  &\mid \textit{Start} + \textit{Start} \mid \textit{Start} - \textit{Start} \mid C \cdot \textit{Start} \\
C ::={}& r_1 \mid \cdots \mid r_k \mid C + C \mid C - C \mid C_0 / C_0 \\
C_0 ::={}& \text{the nonzero constants among } r_1,\dots,r_k
\end{align*}}

\noindent
where $r_1,\dots,r_k$ are the distinct numeric values observed anywhere in the examples, in read states and in written values, with integers included as reals, plus the seeds $0$ and $1$. Multiplication is available only with a constant coefficient, so terms stay affine in the read variables, and division only between observed nonzero constants, one level deep. That bounded ratio lets the grammar express rational coefficients on integer data: CVC5 recovers the running example's \eg{\attr{tot}^w = 0.8\,\attr{tot}^r} by writing $0.8$ as the ratio of an observed written value, $160$, to an observed read value, $200$. As in the cf-guard grammar, the grammar enumerates constants from the data rather than leaving them free, because with free constants CVC5 does not return in acceptable time. The cost of the ratio production is quadratic in the number of distinct observed values, and it is the practical limit on functional e-guards. On the running example, DAIM recovers the discount from a $128$-trace sample but exhausts the call budget on larger samples of the same log, where the constant pool is larger though the target function is identical. String attributes admit a read-variable copy or an observed string constant.

\subsection{Decision-tree learner}
The decision-tree strategy encodes each example as a feature vector: numeric attributes pass through unchanged, Booleans map to $\{0,1\}$, strings are one-hot encoded over the values they take in the examples, and any attribute that is $\bot$ in some example contributes a null-indicator feature. We train a binary classifier (Gini impurity, maximum depth $7$) with scikit-learn~\citep{scikit-learn-2011} and read the guard off the disjunction of the root-to-leaf paths that reach a positive leaf, pruning redundant null tests. This strategy always returns a guard, but the guard is only guaranteed to separate the examples when they are separable in its feature space.

\subsection{Counterexample-guided refinement}
The cost of a SyGuS query grows with the number of examples, so rather than pass the full set at once we refine in the style of CEGIS~\citep{sketching-2006,oracle-guided-synthesis-2010,cegqi-smt-2015} (Algorithm~\ref{alg:cegis}, where $\textsc{take}(m,S)$ returns the first $\min(m,|S|)$ elements of $S$). The loop is stated over $k$ example sets: $k = 2$ for a cf-guard, whose sets are the positives and the negatives, and $k = 1$ for an e-guard, whose single set is the activity's writing events. We synthesize from an initial batch of at most $B_0 = 16$ examples per set, evaluate the candidate on the whole example set, and, if any example fails, admit up to $\Delta = 8$ previously-unseen failures in total across the sets and resynthesize.

Two properties of this loop determine what its results mean. First, only the constraints are restricted to the batch; the grammar, the usable attributes, and the sorts always derive from the full example set. Were the grammar derived from the batch, it would grow from round to round, and a backend reporting infeasibility would be reporting it for a grammar strictly smaller than the problem's own. With the grammar fixed and a round's constraints a subset of the full set, infeasibility on a round is infeasibility for the problem. Second, a round that produces nothing, whether the backend proves infeasibility or exhausts its budget, ends refinement while keeping the candidates earlier rounds produced; the best is then selected and gated. Discarding them would waste a usable guard, since in our runs the round before the last is typically already above accuracy~$0.99$.

The loop stops on convergence, when every remaining failure is already inside the batch, after $T = 8$ rounds, or when the problem's budget of $\Theta = 420$\,s is spent, whichever comes first. Each individual backend call is separately capped at $300$\,s, or at whatever remains of $\Theta$ when that is smaller.

\begin{algorithm}[t]
\caption{Counterexample-guided refinement}
\label{alg:cegis}
\begin{algorithmic}[1]
\REQUIRE example sets $E_1,\dots,E_k$, backend $\textsc{Synth}$; constants $B_0=16,\ \Delta=8,\ T=8$, budget $\Theta=420$\,s
\STATE \textit{$\textsc{Synth}(E,B)$ builds its grammar from all of $E$ but constrains only the batch $B$;}
\STATE \textit{it returns a candidate, or $\bot$ on infeasibility or timeout.}
\STATE $B \gets (\textsc{take}(B_0,E_1),\dots,\textsc{take}(B_0,E_k))$ \COMMENT{current batch}
\STATE $\mathcal{C} \gets \emptyset$ \COMMENT{candidates collected}
\FOR{$t = 1,\dots,T$}
  \IF{$\Theta$ is spent}
    \STATE \textbf{return} $\mathcal{C}$
  \ENDIF
  \STATE $g \gets \textsc{Synth}(E,B)$ \COMMENT{capped at $\min(300\text{\,s},\ \Theta\text{ left})$}
  \IF{$g = \bot$}
    \STATE \textbf{return} $\mathcal{C}$ \COMMENT{a failed round keeps earlier candidates}
  \ENDIF
  \STATE $\mathcal{C} \gets \mathcal{C} \cup \{g\}$
  \STATE $F \gets \{(i,x) \mid x \in E_i,\ g \text{ wrong on } x\}$ \COMMENT{scored on \emph{all} examples}
  \IF{$F = \emptyset$}
    \STATE \textbf{return} $\mathcal{C}$
  \ENDIF
  \STATE $R \gets F \setminus B$
  \IF{$R = \emptyset$}
    \STATE \textbf{return} $\mathcal{C}$ \COMMENT{a larger batch cannot help}
  \ENDIF
  \STATE $B \gets B \cup \textsc{take}(\Delta,R)$ \COMMENT{$\Delta$ in total, across all $k$ sets}
\ENDFOR
\STATE \textbf{return} $\mathcal{C}$
\end{algorithmic}
\end{algorithm}

Being \emph{wrong on} $x$ means $\neg\, g(x)$ for a positive example, $g(x)$ for a negative one, and, for an e-guard, that the synthesized term does not reproduce the value the event wrote.

\subsection{Portfolio}
The portfolio (Algorithm~\ref{alg:portfolio}) runs the strategies concurrently on the same instance under a shared cancellation flag: the first guard of accuracy $1$ cancels the rest and is returned; otherwise the highest-accuracy candidate across all strategies is returned, ties broken toward fewer AST nodes and then shorter expressions. As stated in \S\ref{sec:synthesis}, DAIM commits the returned guard only if it clears both quality gates, accuracy at least $\theta = 0.8$ and size at most $40$ AST nodes, and otherwise rejects the data-dependent cut. E-guards are not raced in a portfolio: SyGuS is the only strategy that produces value terms, and an e-guard is committed only at reproduction accuracy $1$.

\begin{algorithm}[t]
\caption{Portfolio guard synthesis}
\label{alg:portfolio}
\begin{algorithmic}[1]
\REQUIRE positives $P$, negatives $N$, strategy set $\mathcal{S}$
\STATE $\textsl{cancel} \gets \textsl{false}$;\ \ $\mathcal{C} \gets \emptyset$
\FORALL{$S \in \mathcal{S}$ \textbf{in parallel}}
  \STATE $\mathcal{C}_S \gets S(P,N)$ \textbf{if not} $\textsl{cancel}$
  \IF{$\exists\, g \in \mathcal{C}_S : \textsl{acc}(g,(P,N)) = 1$}
    \STATE $\textsl{cancel} \gets \textsl{true}$
  \ENDIF
  \STATE $\mathcal{C} \gets \mathcal{C} \cup \mathcal{C}_S$
\ENDFOR
\STATE \textbf{return} $\arg\max_{g \in \mathcal{C}} \textsl{acc}(g,(P,N))$, ties broken toward shorter expressions
\end{algorithmic}
\end{algorithm}

\subsection{Configuration}
Table~\ref{tab:synth-config} collects the parameters shared by all runs.

\begin{table}[t]
\centering
{\small
\setlength{\tabcolsep}{4pt}
\begin{tabular}{ll}
\toprule
Parameter & Value \\
\midrule
Initial batch $B_0$ & 16 per example set \\
Counterexamples per round $\Delta$ & 8 in total \\
Max refinement iterations $T$ & 8 \\
Refinement budget $\Theta$ & 420 s \\
Backend call timeout & 300 s \\
Min.\ cf-guard accuracy $\theta$ & 0.8 \\
Max.\ guard size & 40 AST nodes \\
Min.\ e-guard accuracy & 1.0 \\
Decision-tree criterion / depth & Gini / 7 \\
IMf edge-filter threshold & 0.05 \\
Sampling seed & \texttt{0x5EED1234ABCDEF01} \\
\bottomrule
\end{tabular}
}
\caption{Synthesis configuration used in all runs. The refinement budget is per synthesis problem and per strategy. Solver/library versions and hardware are in the main-text Implementation paragraph.}
\label{tab:synth-config}
\end{table}

\section{Dataset Details}
\label{app:datasets}

\begin{table}[t]
\centering
{\small
\begin{tabular}{l r r r r}
\toprule
Log & Traces & Events & Activities & Attrs. \\
\midrule
Hospital Billing & 100k & 451k & 18 & 18 \\
Sepsis & 1k & 15k & 16 & 27 \\
Road Traffic Fine & 150k & 561k & 11 & 11 \\
\bottomrule
\end{tabular}
}
\caption{The three real-world event logs used in the evaluation: their number of traces, events, distinct activities, and event-level data attributes.} 
\label{tab:datasets}
\end{table}

Table~\ref{tab:datasets} lists the size of the three event logs used in the evaluation. All data attributes are event-level payload (the logs carry no trace-level attributes). Their datatype mix differs by log: Hospital Billing's attributes are mostly Boolean flags and string-valued codes, plus one integer counter; Sepsis is the most data-rich, mostly Boolean diagnostic and SIRS-criterion flags alongside a few numeric ($\attr{Age}$, $\attr{CRP}$, $\attr{LacticAcid}$, $\attr{Leucocytes}$) and one categorical ($\attr{Diagnose}$) field; and Road Traffic Fine mixes numeric (fine $\attr{amount}$, $\attr{points}$, payment amounts) with categorical ($\attr{article}$, $\attr{vehicleClass}$) attributes.

\section{Discovered Guards}
\label{app:guards}

For each log, we show the decision with the largest guard in the reported net (Table~\ref{tab:daim-vs-cocomot}). In these guards, $\bot$ denotes an unwritten attribute.

\paragraph{Sepsis.}
\act{IV Antibiotics} is administered under
\begin{center}
\cfg{\begin{aligned}
   &\neg\,\attr{SIRSCriteria2OrMore} \wedge \attr{Infusion}\ \vee\\
   &\attr{SIRSCriteria2OrMore} \wedge \neg\,\attr{Infusion}\ \wedge\\
   &\quad\attr{Leucocytes} \neq \bot \wedge \attr{Leucocytes} > 8.3\ \vee\\
   &\attr{SIRSCriteria2OrMore} \wedge \attr{Infusion}\ \wedge\\
   &\quad\neg\,\attr{SIRSCritHeartRate} \wedge \attr{Leucocytes} \neq \bot\ \vee\\
   &\attr{SIRSCriteria2OrMore} \wedge \attr{Infusion} \wedge \attr{SIRSCritHeartRate}
\end{aligned}}
\end{center}
combining the SIRS criteria, the infusion status, and a \attr{Leucocytes} threshold. The portfolio selected the decision tree's candidate, which separates all examples.

\paragraph{Hospital Billing.}
This decision is whether a case goes through the coding, release, and billing activities (\act{CODE OK}, \act{RELEASE}, \act{BILLED}, and five others) or skips them, and the case enters them under
\begin{center}
\cfg{\begin{aligned}
   &\neg\,\attr{flagD} \wedge \attr{speciality} \neq \text{`T'}\ \wedge\\
   &\quad\attr{diagnosis} \neq \bot \wedge \attr{diagnosis} = \text{`PD'}\ \vee\\
   &\neg\,\attr{flagD} \wedge \attr{speciality} = \text{`T'}\ \vee\\
   &\attr{flagD} \wedge \neg\,\attr{isClosed} \wedge \attr{org\_resource} = \text{`ResDA'}\ \vee\\
   &\attr{flagD} \wedge \attr{isClosed}
\end{aligned}}
\end{center}
combining the case's flags, its specialty and diagnosis, and the handling resource. This net comes from the decision-tree strategy, and the guard classifies $99.2\%$ of its examples correctly.

\paragraph{Road Traffic Fine.}
Its single data-dependent choice is a presence check: \act{Add penalty} is entered under \cfg{\attr{notificationType} \neq \bot}, with the complementary silent branch under its negation. Neither strategy produced it, since the pre-synthesis shortcut for presence checks finds it first.

\paragraph{Execution guards.}
Discovered e-guards on the real logs write constants, such as \eg{\attr{state}^w = \text{`Released'}} on \act{RELEASE} and \eg{\attr{isCancelled}^w = \textsl{true}} on \act{DELETE} (Hospital Billing), or \eg{\attr{org\_group}^w = \text{`B'}} on \act{LacticAcid} (Sepsis); Q3 quantifies this across all runs.

\section{Ground-Truth Recovery on the Webshop}
\label{app:ground-truth}

\label{app:webshop}
We ran DAIM on the webshop log of Example~\ref{ex:running}, which a generator produces from the process of Figure~\ref{fig:running} as $1{,}000$ distinct traces. Every choice in that process depends on recorded data, so a perfect guard exists at each one.

From a $128$-trace sample, DAIM recovers the tree of Figure~\ref{fig:running}(b), with the cf-guards \cfg{\attr{vip}} and \cfg{\neg\,\attr{vip}} on the choice and \cfg{\attr{tot} > \attr{bal}} and its negation on the loop, all at accuracy $1.0$. It also recovers the constant e-guard on \act{Ship} and the functional e-guard \eg{\attr{tot}^w = 0.8\,\attr{tot}^r} on \act{Discount}, which reproduces every write in the full log. With the guards, the mean branching factor is $1.00$, against $1.36$ without them.

\section{Sampling Sensitivity}
\label{app:sampling}

Because guard synthesis does not scale to the full log, DAIM mines each model from a sample and scores it on the full, unsampled log; the sample's construction and size therefore affect the discovered net. Table~\ref{tab:sampling} reports full-log trace fitness across sampling configurations, with the best configuration per dataset in bold.

The best configuration differs by dataset: the $256$ largest variants for Road Traffic Fine, and a random $128$-trace sample for Hospital Billing and for Sepsis, whose variants almost never repeat. The sample affects the discovered structure: guard-free fitness ranges from $0.90$ to $0.95$ on Hospital Billing and from $0.64$ to $0.74$ on Sepsis. In the two weakest runs, Hospital Billing on $256$ variants and Sepsis on $256$ random traces, the guards cause the low fitness. Without guards these nets reach $0.93$ and $0.64$, and the decision-tree runs on the same samples reach $0.93$ and $0.63$ with guards. The portfolio instead keeps SyGuS guards that clear the $0.8$ accuracy gate by a small margin ($0.84$ and $0.81$ on their examples), and these guards block traces of the full log.

\begin{table}[t]
\centering
{\small
\begin{tabular}{l r r r r r}
\toprule
& & \multicolumn{2}{c}{Variant reps} & \multicolumn{2}{c}{Random} \\
\cmidrule(lr){3-4}\cmidrule(lr){5-6}
Dataset & CoCoMoT & 128 & 256 & 128 & 256 \\
\midrule
Hospital Billing & 0.89 & 0.89 & 0.75 & \textbf{0.91} & 0.90 \\
Sepsis & 0.55 & 0.60 & 0.66 & \textbf{0.71} & 0.53 \\
Road Traffic Fine & 0.98 & 0.97 & \textbf{0.98} & 0.96 & 0.96 \\
\bottomrule
\end{tabular}
}
\caption{Full-log trace fitness of DAIM across sampling configurations (with guards), for the coupled pipeline with the SyGuS + decision-tree portfolio; CoCoMoT is shown for reference. Bold marks the best configuration per dataset in this table; Table~\ref{tab:daim-vs-cocomot} may report a different one, since it covers all strategies. The variant columns take one trace from each of the largest variants; the random columns take a seeded random sample.}
\label{tab:sampling}
\end{table}

\section{Additional Evaluation Results}
\label{app:eval-tables}

This appendix reports two supporting tables referenced from the evaluation.

Table~\ref{tab:guard-ambiguity} details the ambiguity-reduction result behind Q1: for the highest-fitness DAIM net per dataset, it gives the mean branching factor with guards ignored versus applied, and the reduction the guards achieve.

\begin{table}[t]
\centering
{\small
\setlength{\tabcolsep}{4pt}
\begin{tabular}{l rr r}
\toprule
& \multicolumn{2}{c}{Mean branching} & \\
\cmidrule(lr){2-3}
Dataset & Without guards & With guards & Reduction \\
\midrule
Hospital Billing & 9.95 & 7.74 & 22.2\% \\
Sepsis & 9.02 & 7.24 & 19.8\% \\
Road Traffic Fine & 4.29 & 3.56 & 17.1\% \\
\bottomrule
\end{tabular}
}
\caption{Mean branching factor of the best DAIM net per dataset, with guards ignored vs.\ applied. Lower is less ambiguous; the reduction is the model ambiguity the guards remove. The net is the one reported in Table~\ref{tab:daim-vs-cocomot}: the highest trace fitness, with ties at two decimals broken by the greatest reduction.}
\label{tab:guard-ambiguity}
\end{table}

Table~\ref{tab:cvc5-vs-sklearn-regimes} details the strategy trade-off behind Q3, restricted to the $24$ problems both SyGuS and the decision tree solve to accuracy $1.0$: it groups those problems by which strategy synthesized the perfect guard faster, with the corresponding synthesis-time ranges.

\begin{table}[t]
\centering
{\small
\begin{tabular}{lrcc}
\toprule
Faster strategy & Count & CVC5 time (s) & sklearn time (s) \\
\midrule
CVC5 & 16 & 0.10--0.54 & 0.84--1.05 \\
sklearn & 8 & 1.05--74.04 & 0.87--1.04 \\
\bottomrule
\end{tabular}
}
\caption{CVC5 versus sklearn on the 24 problems both strategies solved to accuracy 1.0. Each row groups the problems by which strategy synthesized the perfect guard faster; synthesis-time ranges are in seconds (min--max).}
\label{tab:cvc5-vs-sklearn-regimes}
\end{table}

\end{document}